\documentclass[aps,reprint,superscriptaddress]{revtex4-2}

\usepackage{graphicx}%
\usepackage{dcolumn}%
\usepackage{bm}%
\usepackage{tabularray}
\usepackage{makecell}
\usepackage{float}
\usepackage{placeins}
\usepackage{caption}
\usepackage{subcaption}
\usepackage{booktabs}
\usepackage{listings}
\usepackage{xspace}
\usepackage[table]{xcolor}
\usepackage{tabularx}
\usepackage{xtab}
\usepackage{array}      %
\usepackage{amsmath, amsthm, amssymb}

\usepackage{hyperref}       

\usepackage{cleveref}

\newcommand{\dataname}{CommonChem\xspace}

\usepackage{amsmath,amsfonts,bm}

\def\eqref#1{equation~\ref{#1}}

\def\1{\bm{1}}

\def\vb{{\bm{b}}}
\def\vc{{\bm{c}}}
\def\vd{{\bm{d}}}

\def\vf{{\bm{f}}}
\def\vg{{\bm{g}}}
\def\vh{{\bm{h}}}

\def\vm{{\bm{m}}}
\def\vn{{\bm{n}}}

\def\vp{{\bm{p}}}

\def\vr{{\bm{r}}}
\def\vs{{\bm{s}}}

\def\vu{{\bm{u}}}

\def\vw{{\bm{w}}}
\def\vx{{\bm{x}}}

\DeclareMathAlphabet{\mathsfit}{\encodingdefault}{\sfdefault}{m}{sl}
\SetMathAlphabet{\mathsfit}{bold}{\encodingdefault}{\sfdefault}{bx}{n}

\newcommand{\R}{\mathbb{R}}

\newcommand{\modelname}{\texorpdfstring{$\raisebox{0.5ex}{$\bm{\chi}$}_{0}$}{$\chi_0$}\xspace}

\begin{document}

\preprint{APS/123-QED}

\title{\textbf{\modelname: Empirical Laws Guide Atomistic Modeling at Scale} 
}%

\author{Eric Qu}
\thanks{Equal contribution, random order.}
\affiliation{UC Berkeley}
\affiliation{NVIDIA}

\author{Tobias Kreiman}
\thanks{Equal contribution, random order.}
\affiliation{UC Berkeley}

\author{Kelvin Lee}
\affiliation{NVIDIA}

\author{Atul Thakur}
\affiliation{NVIDIA}

\author{Yutong Bai}
\affiliation{UC Berkeley}

\author{Aditi S. Krishnapriyan}
\affiliation{UC Berkeley}
\affiliation{LBNL}

\begin{abstract}

Computational modeling underpins advances across physics, chemistry, and materials science, and growing quantum mechanical datasets and compute create an opportunity for more general atomistic models. We show that \textit{empirical laws} can systematically guide this scaling of resources, informing chemistry-dependent data sampling, compute-optimal model sizes, and hyperparameters, while also predicting how learned physical properties improve with scale. To study these scaling laws and efficiently leverage modern hardware, we develop \modelname, a graph-free model that learns atomic locality from data. With a single set of weights, \modelname achieves state-of-the-art performance on both experimental and computational evaluations covering molecules, catalysts, and materials. We show that \modelname deploys practically at scale: distillation produces faster models while retaining accuracy and less than an hour of fine-tuning adapts the model to higher levels of theory, enabling modeling across electrolytes, catalyst surfaces, and billion-atom systems. As data and compute expand, pairing general architectures with empirical scaling laws offers a principled path to exploring new chemistries and objectives without costly redesign for each task. We hope \modelname provides a framework for harnessing these growing resources and look forward to working with the community to push the frontier of data-driven chemistry. We open-source our models \href{https://ask-berkeley.github.io/chi}{here}.

\end{abstract}

\maketitle

\begin{figure*}
    \centering
    \includegraphics[width=\linewidth]{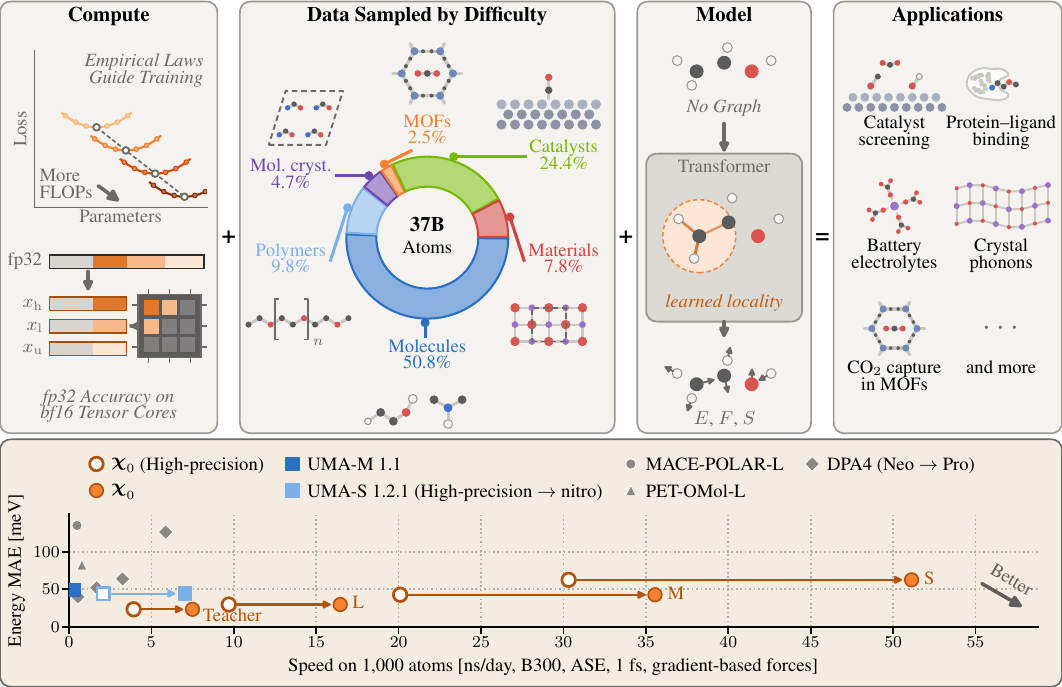}
    \caption{\textbf{The \modelname framework: a systematic approach to scaling atomistic modeling establishes a new speed–accuracy Pareto frontier.} We develop a new recipe for training atomistic models at scale by studying compute, data, and architecture together. \emph{Top left:} Empirical scaling laws guide model size and hyperparameter choices as a function of compute. \emph{Top middle:} Estimates of how hard each chemistry is to learn inform data sampling. \emph{Top right}: Prior work has shown that graph-free models can learn atomic interactions \citep{kreiman2025transformersdiscovermolecularstructure} and attention-based MLIPs can capture long-range behavior \citep{qu2026recipescalableattentionbasedmlips}. Building on this, we develop a graph-free architecture without edge features that efficiently leverages modern hardware and learns atomic locality. These components enable a single set of weights to model molecules, materials, catalysts, and beyond. \emph{Bottom:} We distill from the resulting \modelname Teacher model, which establishes a new speed–accuracy Pareto frontier. On OMol25, \modelname achieves $2\times$ lower energy MAE than UMA at equal simulation speed, while the small model is nearly $10\times$ faster and more accurate across a range of benchmarks. These results suggest that general approaches that learn physical structure from data outperform hand-designed and chemistry-specific architectures today while remaining well positioned to effectively leverage growing data and compute resources. Results are current as of 12/16/26.
}

    \label{fig:overview}
\end{figure*}

\section{Introduction}

Computational modeling of atomistic systems underpins many scientific and technological challenges, from drug discovery and materials design to battery development and carbon capture. For decades, researchers have relied on \textit{ab initio} methods to predict atomic interactions \citep{Perdew1996, Chai2008, Kohn1965}. While remarkably successful, these methods incur computational costs that limit the length- and time-scales that can be studied. Machine-learned interatomic potentials (MLIPs) offer a more efficient alternative by learning to predict the potential energy surface from \textit{ab initio} data. This enables them to approximate quantum mechanical accuracy at a fraction of the computational cost, while providing a foundation for predicting a wide range of downstream properties.

MLIPs have traditionally relied on physics-inspired architectures that incorporate domain knowledge through hand-designed representations of atomic interactions, local neighborhoods, and symmetries \citep{Behler2007, schutt_schnet_2017, Batzner_2022nequip, wood2026umafamilyuniversalmodels, aimnet2019, Lysogorskiy2026, oh2026lightweightuniversalmachinelearninginteratomic, drautz2019, bartok2013SOAP, behler2026strategicroadmapatomisticmachinelearning, rhodes2025orbv3atomisticsimulationscale, liao2023equiformerequivariantgraphattention, Deng2023-qn, Chen2022-qb, yang2024mattersim, takamoto2021pfp, anstine2025aimnet2, gap, THOMPSON2015316, Zhang2024, Kim2024, schutt2021PAINN, deringer_machine_2019, lilienfeld2020, vadgama2025probingequivariancesymmetrybreaking, charron2025navigating}. These architectures have substantially advanced the field, reflecting a particular approach to incorporating physical knowledge: embedding it directly into the model architecture. However, architectures built around hand-designed representations and specialized operations can make adapting to new tasks and chemistries costly, often requiring additional redesign and tuning. Their reliance on sparse operations can also limit their efficiency on modern hardware, which is optimized for dense matrix computations (see \Cref{fig:mfu}). 

More broadly, MLIP development remains largely centered on architectural design, leaving open opportunities to study the interplay between data, training objectives, and evaluation. Recent efforts have expanded the scope of MLIP development through training on increasingly diverse chemistries \citep{wood2026umafamilyuniversalmodels} and exploring flexible models that learn physical structure from data \citep{kreiman2025transformersdiscovermolecularstructure, qu2026recipescalableattentionbasedmlips, bigi2026pushinglimitsunconstrainedmachinelearned, NEURIPS2024_fad8e191}. These developments reflect a broader shift in deep learning away from designing specialized approaches for individual tasks and toward general-purpose methods that efficiently scale with data and computation \citep{NIPS2012_c399862d, vaswani2023attentionneed,levine2016endtoendtrainingdeepvisuomotor}. While hand-designed architectures are not inherently incompatible with this shift, the aforementioned costs of redesigning models for new tasks and the limited hardware efficiency of irregular operations can make it difficult to fully leverage growing resources. General-purpose approaches that learn from diverse data and transfer across applications are therefore well positioned to benefit from continued growth in data and compute \citep{Yuan2026, ko2026foundational}.
 
To develop atomistic models that can leverage these growing resources, we systematically study MLIP development across training data, evaluation, and model design. We establish empirical laws that guide chemistry-dependent data sampling, determine compute-optimal model sizes and hyperparameters, and predict how learned physical properties improve with scale. Guided by these insights, we develop \modelname, a graph-free model---without any edge information or pre-defined pairwise interactions---that learns atomic locality directly from data. Trained with a single set of weights on the largest available quantum chemistry datasets, \modelname achieves state-of-the-art performance across multiple molecular, catalytic, and materials evaluations. This includes strong agreement with experimental measurements of organic liquids, electrolytes, materials, and molecular crystals. Through model distillation and an implementation that uses hardware up to $50\times$ more efficiently than existing models, our approach substantially expands the Pareto frontier of speed and accuracy, enabling fine-tuning to higher levels of theory in under an hour and simulations of systems containing up to one billion atoms (see \Cref{fig:overview} and \Cref{fig:large_bio_case}).

While MLIPs provide an important starting point, the frameworks studied by \modelname extend beyond predicting energies and forces towards general atomistic models that support a much wider range of scientific tasks. As data and compute continue to grow, these general-purpose, data-driven approaches offer a path toward increasingly broad, fast, and capable models. We release our models and code at \url{https://ask-berkeley.github.io/chi}, and look forward to working with the community to push this frontier forward.

\begin{figure*}[t]
    \centering
    \includegraphics[width=0.9\linewidth]{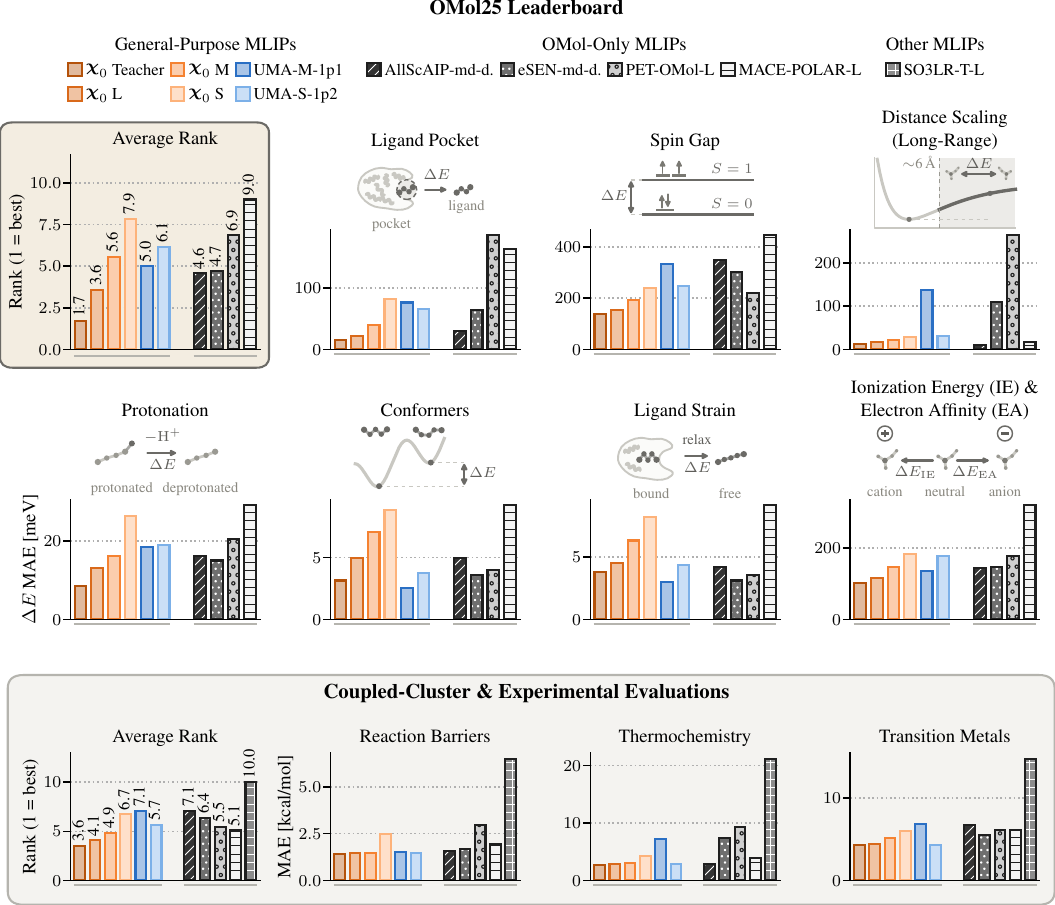}
    \caption{\textbf{\modelname achieves state-of-the-art performance on the OMol25 leaderboard and outperforms previous MLIPs across coupled-cluster and experimental evaluations.} We evaluate \modelname on the OMol25 leaderboard, which spans diverse chemical environments, including high-spin systems, charged systems, and long-range interactions. \modelname achieves significantly lower errors than UMA and outperforms models trained only on OMol25, with particularly strong performance on evaluations involving high spin and charge. We also show a representative subset of coupled-cluster and experimental evaluations, where \modelname achieves lower errors than UMA and outperforms models trained only on molecules or models explicitly designed to handle charge and spin. We provide the full results for all the coupled-cluster and experimental evaluations in \Cref{tab:ccsd_benchmarks}.}
    \label{fig:omol_leaderboard}
\end{figure*}

\begin{figure*}
    \centering
    \includegraphics[width=\linewidth]{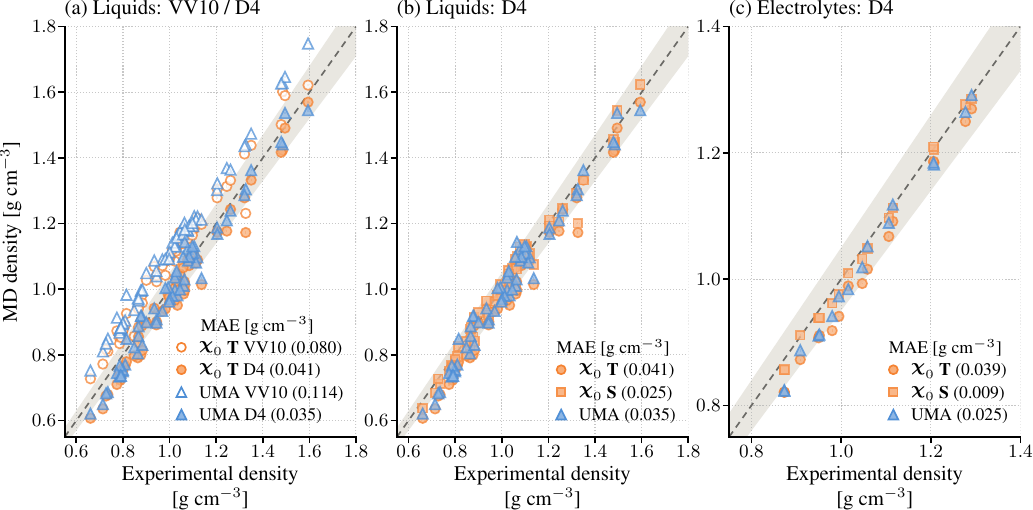}
    \caption{\textbf{\modelname accurately predicts liquid densities in nanosecond-scale NPT simulations.} We run NPT simulations at $298$K and $1$atm for $1$ ns to estimate the liquid densities using \modelname. We compare \modelname's predicted densities to experimental values. a) Liquid densities (experimental data from \citet{weber2025efficientlongrangemachinelearning}). At the OMol25 level of theory, \modelname is more accurate than UMA. Both models exhibit a systematic density bias, which, consistent with prior work, likely arises from the VV10 dispersion correction in the original labels. b) Fine-tuning on D4-corrected data reduces the bias. c) Electrolyte densities (experimental data from  \citet{amin2026distillinglargescalemachinelearning}). \modelname also accurately predicts electrolyte densities compared to experiment. The small student \modelname model (\modelname S), which is distilled from the Teacher (\modelname T), achieves the lowest errors on average across both benchmarks, while being $10\times$ faster than UMA-1.2.}
    \label{fig:liquid_density}
\end{figure*}

\begin{figure*}
    \centering
    \includegraphics[width=\linewidth]{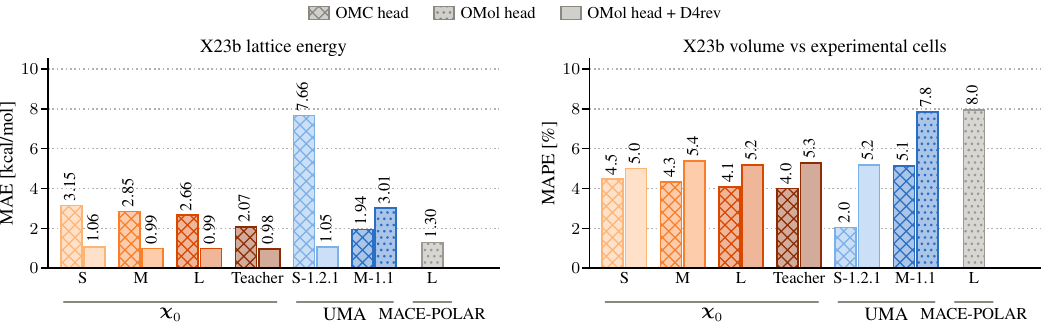}
    \caption{\textbf{Comparing molecular crystal predictions against experimental values.} We compare predictions from \modelname's OMol and OMC heads to the experimental values in X23b \citep{Dolgonos2019}. The OMol dataset is at a higher level of theory than OMC and results in better lattice energy predictions, while the OMC head receives stress supervision during training and results in better volume predictions. The distilled \modelname models have low error, while being significantly faster than the UMA-S-1.2.1 (10$\times$) and MACE-POLAR-L models ($100\times$).}
    \label{fig:omc_x23}
\end{figure*}

\section{Evaluating \modelname Across Diverse Chemical Environments}

\begin{figure*}
    \centering
    \includegraphics[width=\linewidth]{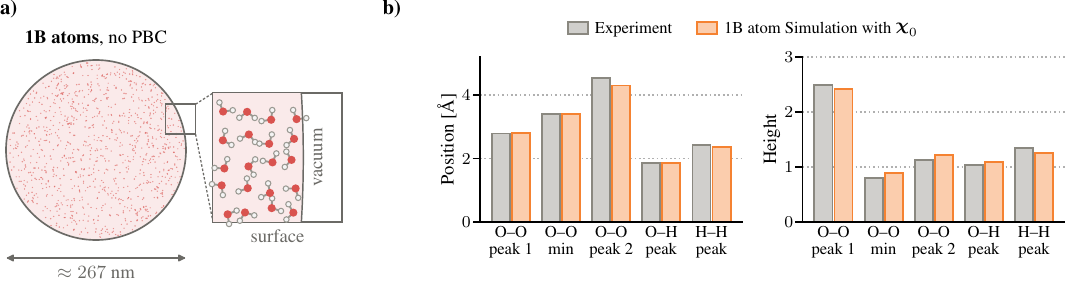}
    \caption{\textbf{\modelname simulates 1 billion atoms of water.} As a proof-of-concept to test how far we can scale simulations with \modelname on modern hardware, we simulate 1B atoms of water (about $267$nm across) on a GB300 NVL72 rack. As a first check that the model produces physically meaningful results at this scale, we compare the resulting radial distribution function against experiment \citep{Soper2000}. While much remains to be tested, this demonstration suggests that \modelname can simulate systems several orders of magnitude larger than the structures in its training data.}
    
    \label{fig:large_bio_case}
\end{figure*}

We evaluate \modelname across a broad set of tasks, spanning molecules, materials, and catalysis to show both its strengths and remaining weaknesses. This includes 
multi-nanosecond simulations (see \Cref{fig:catalysis_md} and \Cref{fig:liquid_density}) and modeling systems up to 1B atoms (see \Cref{fig:large_bio_case}). Across many tasks, we find that \modelname achieves state-of-the-art accuracy and efficient execution on modern hardware. Our main comparison is against the best-performing UMA model for each task, as UMA is the primary  universal model trained from scratch across multiple chemistries. Where appropraite, we also include models trained on individual datasets. All results are current as of 12/16/26.

\subsection{Molecules}

We evaluate \modelname across standard DFT and gold-standard coupled-cluster benchmarks. We then run MD simulations and compare the results to experimental values. We first report performance on the OMol25 leaderboard \citep{levine2026openmolecules2025omol25}. Its reference calculations are at the $\omega$B97M-V/def2-TZVPD level of theory, spanning tasks with long-range interactions and high spin and charge. Since the primary molecular training data for \modelname comes from OMol25, the leaderboard provides a measure of how accurately the model captures phenomena at the same level of theory it was trained on. \Cref{fig:omol_leaderboard} shows that \modelname achieves a new state-of-the-art on the OMol25 leaderboard, and outperforms the UMA models by a wide margin. In particular, \modelname handles spin and charge significantly better than prior approaches \citep{batatia2026macepolar1polarisableelectrostaticfoundation, levine2026openmolecules2025omol25, bigi2026pushinglimitsunconstrainedmachinelearned, kabylda2026so3lrtaurigenerallyapplicable, li2026dpa4pushingaccuracycostfrontier}, and naturally handles long range interactions with its learned receptive field. 

We observe that absolute errors on the OMol25 leaderboard relaxation tasks (ligand strain, conformers, and protonation) are relatively low. The primary disagreements between models arise when a model finds a different, lower-energy local minimum, which we confirm by rerunning DFT at the $\omega$B97M-V/def2-TZVPD level of theory. We estimate that these cases account for more than $70\%$ of the apparent model errors on these tasks, particularly for the RMSD metric. Thus, much of the remaining error reflects differences in the local minima found by each model rather than failures to find lower-energy structures. Performance on these relaxation tasks therefore appears largely saturated (see \Cref{sec:disc} for a more detailed discussion).

We next evaluate \modelname on gold-standard coupled-cluster and experimental benchmarks to assess its accuracy beyond the level of theory of its training data. We compile reference calculations spanning reaction barriers, transition metals, and other challenging chemical systems (see Appendix for the full list of evaluations). Overall, \modelname achieves lower average errors than UMA. It also outperforms MACE-POLAR-L, a model trained only on molecules with explicit architectural choices to handle charge and spin \citep{batatia2026macepolar1polarisableelectrostaticfoundation} (see \Cref{fig:omol_leaderboard}).

We also compare predicted liquid \citep{weber2025efficientlongrangemachinelearning} and electrolyte \citep{amin2026distillinglargescalemachinelearning} densities against experimental measurements (\Cref{fig:liquid_density}). We estimate densities using NPT simulations with the Martyna–Tobias–Klein barostat. Notably, these simulations require stress predictions, though the model never sees stress labels for molecules during training because the OMol25 training data is non-periodic. Across both liquids and electrolytes, \modelname predictions correlate strongly with experiment. The small \modelname model also gives accurate density estimates while running $10\times$ faster than UMA-1.2. Consistent with prior work, we observe a small systematic bias in liquid density predictions, likely due in part to the dispersion correction used in the original OMol25 dataset. Alternative dispersion corrections reduce the bias.

Finally, we compare predicted lattice energies and cell volumes against experimental measurements from \citet{Dolgonos2019}. We evaluate both the OMol head and the OMC head \citep{gharakhanyan2025openmolecularcrystals2025}, which predicts at the PBE+D3(BJ) level of theory. The teacher model and all three distilled models accurately predict both lattice energies and cell volumes. The OMC head predicts volumes more accurately, likely because its training data includes stress supervision, whereas the OMol head predicts energies more accurately, likely because its training data uses a higher level of theory than the PBE level in OMC.

\begin{figure*}
    \centering
    \includegraphics[width=\linewidth]{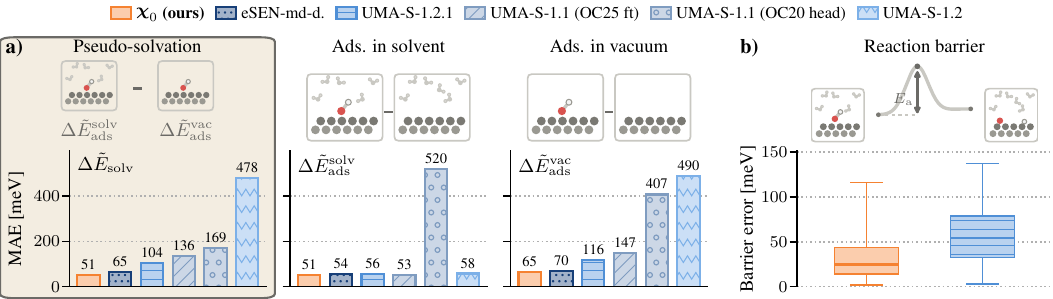}
    \caption{\textbf{Modeling interactions at solid-liquid interfaces with \modelname.} a) We predict pseudo-solvation energies by calculating the difference in adsorption energies in solvent and in vacuum, following \citet{sahoo2026oc25}. \modelname halves the error in predicted solvation energies compared to UMA models, and also beats eSEN-md-d, a non-conservative model that was trained only on OC25. b) We also evaluate the model's predictions of solvated surface-reaction barriers. We study molecules adsorbed on metal surfaces in explicit water that undergo bond cleavage to form surface-bound fragments, such as $OH* \rightarrow O* + H*$ and $CO* \rightarrow C* + O*$, where * denotes surface adsorption. We run nudged elastic band calculations with DFT to get a reference transition state and activation barrier connecting the relaxed reactant and product structures. \modelname achieves a mean barrier MAE of $34.1$ meV, compared with $57.6$ meV for UMA-S-1.2.1---a $40.7$\% reduction (two-sided paired permutation test, $p = 0.0065$). } %
    \label{fig:catalysts_evals}
    {\phantomsubcaption\label{fig:adsorption_oc25}}
    {\phantomsubcaption\label{fig:barrier_oc25}}
\end{figure*}

\subsection{Catalysts}

We examine \modelname's performance on a diverse set of catalysis workflows, ranging from calculating adsorption and solvation energies to running molecular dynamics and predicting free energy curves. We first predict pseudo-solvation energies by evaluating adsorption differences with and without a solvent, following the evaluations in OC25 \citep{sahoo2026oc25}:
$$\Delta E_{solv} = \Delta E_{ads}^{(solvent)} - \Delta E_{ads}^{(vacuum)},$$
where $\Delta E_{ads}^{(solvent)}$ is the adsorption energy in a solvent:
$$\Delta E_{ads}^{(solvent)} = E_{slab+solv+ads} - E_{slab+solv} - E_{ads},$$
and $\Delta E_{ads}^{(vaccuum)}$ is the adsorption energy in a vacuum:
$$\Delta E_{ads}^{(vacuum)} = E_{slab+ads} - E_{slab} - E_{ads}.$$
Note that following \citep{sahoo2026oc25}, we omit any relaxations or MD and instead use single-point calculations to keep this evaluation deterministic. We use VASP \citep{Kresse1994, Kresse1996, Kresse1996_2, Kresse1999} to calculate the reference labels, choosing a diverse set of structures from the OC25 validation set. \Cref{fig:adsorption_oc25} shows that \modelname performs strongly, with significantly lower errors than UMA, which suffers from a heavy-tailed error distribution.  

We further evaluate \modelname on 24 solvated surface-reaction barriers computed using DFT nudged elastic band (NEB) calculations at the same level of theory as OC25 (see \Cref{fig:barrier_oc25}). These evaluations cover bond-cleavage reactions of molecules adsorbed on metal surfaces in explicit water, in which adsorbed species (denoted by $*$) dissociate into surface-bound fragments, such as $OH \rightarrow O* + H*$ and $CO* \rightarrow C* + O*$. \modelname achieves a mean barrier MAE of $34.1$ meV, compared to $57.6$ meV for UMA-S-1.2.1, a $40.7\%$ reduction (two-sided paired permutation test, $p=0.0065$).

We run both biased and unbiased MD simulations at solid-liquid interfaces. \modelname accurately reproduces the AIMD oxygen density profiles along platinum and gold interfaces (see \Cref{fig:catalysis_md}). We also run metadynamics for up to $8$ ns of total sampling time to estimate the free energy profile of CO dimerization as a function of the $C-C$ distance at a copper-water interface. \modelname accurately reproduces the \textit{ab initio} profile of \citet{Kristoffersen2021}, while being significantly faster than DFT and the eSEN model used in \citet{sahoo2026oc25}.

\subsection{Materials}

\begin{figure*}
    \centering
    \includegraphics[width=\linewidth]{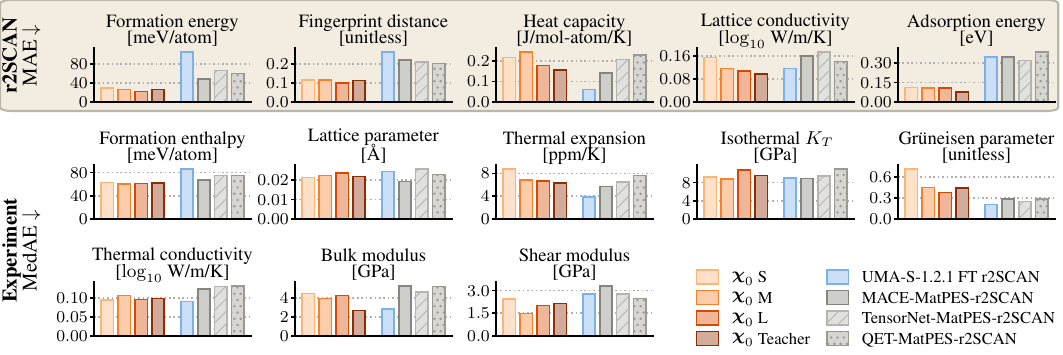}
    \caption{\textbf{Performance on materials evaluations.} We report \modelname's errors against the r2SCAN and experimental references from MatCalc \citep{liu2026matcalcworkflowharnessmaterials}. \modelname achieves the lowest errors on average across the r2SCAN references. \modelname is among the best on the experimental targets, although all models have relatively high error compared to experiment for many tasks. Unlike UMA and other models, which fine-tune all their weights for r2SCAN and thereby require further fine-tuning to predict at other levels of theory, we adapt \modelname with an additional r2SCAN prediction head in under an hour (5k steps). This preserves the pretrained weights and their general capabilities across other tasks and levels of theory.}
    \label{fig:matcalc}
\end{figure*}

We evaluate \modelname on bulk materials by comparing its predictions against r2SCAN and experimental references from MatCalc \citep{liu2026matcalcworkflowharnessmaterials}. As shown in \Cref{fig:matcalc}, \modelname achieves the lowest average errors across the r2SCAN evaluations, and is among the best-performing models \citep{simeon2023tensornetcartesiantensorrepresentations, ko2026linearscalingchargeawarefoundationpotential, kaplan2025foundationalpotentialenergysurface} on the experimental targets, although all models exhibit relatively large errors on many experimental properties. Notably, other models, including UMA, fine-tune all their weights specifically for r2SCAN, requiring additional fine-tuning to make predictions at other levels of theory. In contrast, we adapt \modelname to r2SCAN using LoRA \citep{hu2021loralowrankadaptationlarge} and an additional prediction head, requiring only one hour of fine-tuning (5k steps) while preserving the original base weights. This allows the same model to retain its general capabilities across levels of theory and tasks while achieving strong performance on r2SCAN. This transfer further suggests that \modelname learns representations that generalize across atomistic modeling tasks and levels of theory.

These results also highlight the importance of data availability. While scaling \modelname yields substantial improvements in data-rich regimes such as OMol25 and OC25, bulk materials remain a more data-limited setting in which all models struggle to achieve low errors against experiment. As diverse, high-quality materials data becomes more widely available, we expect scalable approaches like \modelname to provide an increasingly important advantage.

We also find that strong performance on computational benchmarks does not necessarily translate to improved agreement with experiment~\cite{liu2026matcalcworkflowharnessmaterials, mannan2026uniffbenchevaluatinguniversalmachine}. More broadly, many computational materials benchmarks have become saturated and suffer from inconsistencies in their reference labels (see \Cref{sec:disc}). Developing more representative materials datasets and challenging evaluations that better reflect experimental measurements and real-world utility remains an important direction for the MLIP community.

\begin{figure}
    \centering
    \includegraphics[width=\linewidth]{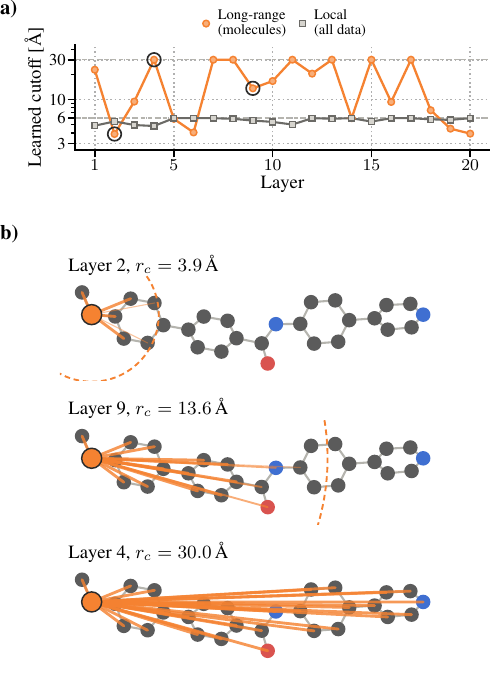}
    \caption{\textbf{\modelname learns locality at each layer.} During training, we allow gradients to propagate to the envelope function, enabling the model to learn during training the shape and cutoff of its interactions. a) We plot \modelname's learned cutoff at each layer. Even though cutoffs are initialized at $5$Å, the model naturally expands the receptive field in certain layers and shrinks it in others. b) We visualize the interactions at different layers on a molecule. Thicker and darker lines represent stronger learned interaction by the model (including $q\cdot k$ and the bias).}
    \label{fig:learned_physics}
    {\phantomsubcaption\label{fig:cutoffs}}
    {\phantomsubcaption\label{fig:visual_cutoffs}}
\end{figure}

\subsection{Probing \modelname's learned locality}

We visualize \modelname's learned receptive field in \Cref{fig:learned_physics}. We split the attention heads in \modelname into two groups, one with a maximum cutoff of $30$Å used for molecules, and the rest with a maximum cutoff of $6$Å used for all systems. While all cutoffs are initialized at $5$Å, by the end of training, the model learns a diverse set of cutoffs, ranging from below $4$Å all the way to the maximum of $30$Å (see \Cref{fig:cutoffs}). \Cref{fig:visual_cutoffs} illustrates the learned attention at different layers, including $q\cdot k$ and the bias. By allowing the training to optimize the cutoffs, different layers naturally learn features for varying receptive fields. 

\section{Training Recipe for \modelname}

We study the different components of atomistic model development. We first describe our strategy for learning locality in a graph-free model (\Cref{sec:model_arch}), and then discuss training with heterogeneous labels in \Cref{sec:multitask}. We also study empirical laws that dictate the difficulty of different dataset chemistries and guide the computational trade-off between training steps and model parameters (see \Cref{sec:empirical_laws}). Putting the model, data, and computational insights together, including an efficient implementation on modern hardware (\Cref{sec:kernels}), culminates in the training of the \modelname Teacher model. From this Teacher model, we then distill  smaller student models to trace the speed-accuracy Pareto frontier (see \Cref{sec:distillation}).

\begin{figure*}
    \centering
    \includegraphics[width=\linewidth]{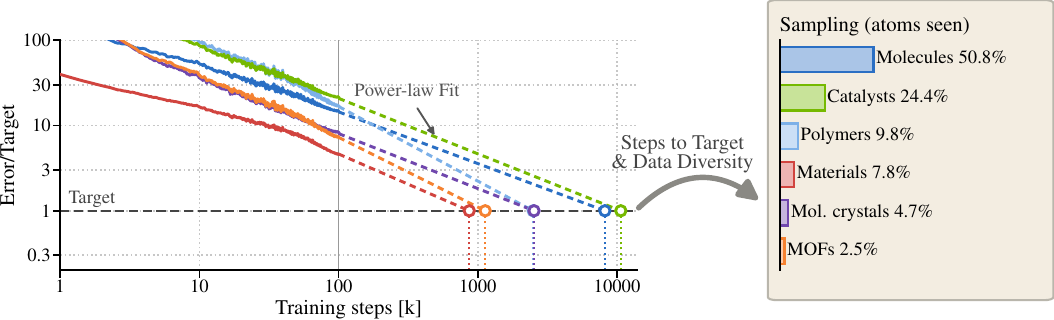}
    \caption{\textbf{Empirical laws dictate the subsampling of different chemistries during training.} We train one model with a separate output head for each chemistry subset (molecules, materials, catalysts, etc.) for 100k steps, on a mixture in which every subset contributes the same number of atoms. For each subset, we fit a power law to its training error and predict how many steps it will take to reach a target, set to half the error of the best existing model on that subset. The more steps needed to reach the target, the more challenging the chemistry is and the more we sample it during training. We also discount the sampling of datasets with many correlated frames. This informs our data sampling rate, balancing progress on each chemistry during training.}
    \label{fig:data_difficulty}
\end{figure*}

\subsection{Model Architecture}
\label{sec:model_arch}

Prior work showed that a graph-free model can learn interatomic interactions \citep{kreiman2025transformersdiscovermolecularstructure} and how attention mechanisms can capture long-range relationships \citep{qu2026recipescalableattentionbasedmlips}. Building on both, we design \modelname as a Transformer \citep{vaswani2023attentionneed} with a geometry-dependent attention bias. Attention acts directly on atomic features; we \emph{do not store edge representations or prescribe a graph structure}, leaving interatomic relationships to be learned through a scalar attention value (further architectural details appear in \Cref{sec:details_model}). For a system of $N$ atoms with hidden states $\vh \in \R^{N\times d}$, each layer applies the attention update,
\begin{equation}
    \label{eqn:attention}
    \text{softmax}[QK^\top + B(\vr/r_c, A)]V,
\end{equation}
where $Q,K,V$ are the standard query, key, and value matrices, $A$ encodes the unit cell for periodic systems, and $\vr$ denotes pairwise atomic displacements which is scaled by a \emph{learned} radial cutoff $r_c$. Gradients propagate through $r_c$ so each head adapts its spatial range during training, from local cutoffs near $3$\,\AA{} out to tens of \AA ngstr\"oms (\Cref{fig:cutoffs}). Between atoms $i$ and $j$, the scalar bias is,
\begin{equation}
\label{eqn:bias}
    B_{ij} = \log \sum_L e^{R_{ijL} + C_{ijL}},
\end{equation}
summed over periodic lattice images $L$ (a single term for non-periodic systems), with radial cutoff term $R$ and radial-angular gate $C$ given by,
\begin{align}
    R_{ijL} &= m\left[1 - \varepsilon\left(\frac{\|\vr_{ijL}\|_2}{r_c}\right)\right],\\
    C_{ijL} &= \sum_{\rho, \alpha} u_i^{\rho\alpha}\, w_j^{\rho\alpha}\, \phi_\rho(\|\vr_{ijL}\|_2)\, Y_\alpha\left(\frac{\vr_{ijL}}{\|\vr_{ijL}\|_2}\right).
\end{align}
Here $C_{ijL}$ expands each displacement vector in a small radial basis $\phi_\rho$ and spherical harmonics $Y_\alpha$, weighting each basis function by learned linear projections $\vu_i = W_u \vh_i$ and $\vw_j = W_w \vh_j$ of the atomic features (written $u,w$ to distinguish them from $Q,K$). The dot product $QK^\top$ scores atom pairs purely by feature similarity, whereas $C_{ijL}$ introduces distance- and angle-dependent interactions conditioned on both atoms' features. Outside the cutoff, $R_{ijL}$ suppresses attention via a polynomial envelope,
$$\varepsilon(x) = \left(1 - x^\alpha\right)^\beta, \quad x = \frac{\|\vr_{ijL}\|_2}{r_c},$$
\emph{with learnable $r_c, \alpha, \beta$ setting the cutoff radius and decay profile}, and a fixed constant $m < 0$ driving $B_{ij} \ll 0$ as $\|\vr_{ijL}\|_2 \to r_c$ so attention weights go smoothly to zero. Each layer divides its heads into short-range heads ($r_c \le 6$\,\AA) used for all systems and long-range heads ($r_c \le 30$\,\AA) active only on non-periodic systems, followed by a residual MLP block as in a standard Transformer. While prior MLIPs have incorporated long-range electrostatics, charge, and spin through explicit charge-equilibration, reciprocal-space, or polarization modules \cite{4gnn_ko_2020,Cheng2025,ramasubramanian2025reciprocalspaceattentionlearning,Thomas2025,grasselli2026longrangeelectrostaticsatomisticmachine,anstine2025aimnet2,Kalita2025}, \modelname captures these interactions through its learned long-range attention heads and a global charge--spin embedding.

Smooth decay of attention at $r_c$ yields continuous energy gradients for energy-conserving NVE molecular dynamics, and the log-sum-exp over periodic images preserves cell-dependent extensivity (see \Cref{sec:details_model} for further details on the architecture). We find that removing the radial-angular gate $C$ has minimal effect on newer, chemically diverse datasets (OMol25, OC25) and degrades accuracy mainly on older, more redundant ones (OMat24, OC20). As larger and more diverse datasets become available, particularly for bulk materials (see \Cref{sec:disc} for more detailed discussion about data), simpler purely radial biases should suffice.

\subsection{Learning from Heterogeneous Labels and Sampling Chemistries by Difficulty}
\label{sec:multitask}

The first step in dealing with diverse chemistries is determining the sampling rate for different datasets during training \citep{levine2026openmolecules2025omol25, barrosoluque2024openmaterials2024omat24, sahoo2026oc25, Chanussot2021, gharakhanyan2025openmolecularcrystals2025, levine2026openpolymers2026opoly26, Sriram_2026, mazitov2025massiveatomicdiversitycompact, kaplan2025foundationalpotentialenergysurface}. Each chemistry might present a different level of difficulty for the model to learn, both depending on the learning algorithm and the quality of the data. Since constituent datasets differ by orders of magnitude in both size and quality, sampling strictly by dataset size risks allocating excessive compute to easy, repetitive subsets \citep{brown2020language}. We tackle this question empirically with a short training run of 100k steps, in which one model with a separate output head for each data subset is trained on a mixture where every subset contributes the same number of atoms. For each subset, we fit a power law to its training energy and force errors and extrapolate to predict the number of steps needed to reach a target, set to half the error of the best existing model (see \Cref{fig:data_difficulty} and \Cref{sec:empirical_details}). These predicted steps span orders of magnitude, with most molecular subsets in OMol25 requiring roughly $10\times$ more steps than bulk crystals in OMat24. Paired with the estimated redundancy in each data---OC20 has multiple frames for each chemical composition---we use the predicted steps-to-target to guide our data sampling (see \Cref{fig:data_difficulty} and \Cref{fig:overview}) and balance progress on each chemistry during training. We call the combination of the datasets with our sampling weights \emph{\dataname} (see \Cref{tab:dataset_map} for the full sampling breakdown).

The datasets in \dataname span multiple density functionals, dispersion corrections, DFT software, and numerical settings, assigning different energies and forces to identical geometries. Sharing every parameter across datasets forces the model to fit contradictory labels, while training an isolated output head per dataset limits transfer across levels of theory.

To share representations without conflating incompatible references, all datasets use a single Transformer backbone and share output heads whenever they use the same density functional. Empirical dispersion corrections are analytic, so we subtract them from training targets and add them back at inference, allowing datasets that differ only in dispersion treatment to share a head as well. We capture remaining differences from software packages, pseudopotentials, or integration grids with a learned dataset-identity embedding, paired with per-dataset elemental reference energies $e^{\text{ref}}_{d}$ and normalization constants $\mu_d, \sigma_d$ (see \Cref{tab:dataset_map}).

Non-equilibrium geometries produce heavy-tailed energy and force distributions spanning several orders of magnitude. We therefore apply an $\operatorname{arcsinh}$ target compression, a standard transformation for signed heavy-tailed quantities that is linear near zero and logarithmic in the tails \citep{burbidge1988alternative, lupton1999modified}. From per-atom outputs $\epsilon_i$, the predicted total energy is,
\begin{equation}
    \label{eqn:energy}
    E = \sum_{i=1}^{N} \left[ e^{\text{ref}}_{d}(z_i) + \mu_d + \sigma_d \sinh(\epsilon_i) \right],
\end{equation}
where $z_i$ is the atomic number of atom $i$, and applying $\sinh$ per atom before summing preserves size extensivity. In the loss, we compress the normalized per-atom energy and the force magnitude via,
\begin{align}
    \tilde{E} &= \operatorname{arcsinh}\left(\frac{E/N - \bar{e}^{\text{ref}}_d - \mu_d}{\sigma_d}\right), \\
    T(\vf_i) &= \frac{\vf_i}{\|\vf_i\|_2}\, \operatorname{arcsinh}\left(\frac{\|\vf_i\|_2}{\sigma_d}\right),
\end{align}
where $\bar{e}^{\text{ref}}_d$ is the structure's mean elemental reference energy; rescaling $\vf_i$ only by its norm $\|\vf_i\|_2$ preserves rotational equivariance for this normalization transform. This $\operatorname{arcsinh}$ Transform significantly improves training stability and performance, especailly for larger model sizes. 

For a batch $\mathcal{B}$ with $N_s$ atoms in structure $s$, the supervised loss sums energy, force, and stress errors:
\begin{align}
    \mathcal{L}_E &= \frac{1}{|\mathcal{B}|} \sum_{s \in \mathcal{B}} \big| \tilde{E}_s - \tilde{E}^{\text{DFT}}_s \big|, \label{eqn:loss_e}\\
    \mathcal{L}_F &= \frac{1}{\sum_{s \in \mathcal{B}} N_s} \sum_{s \in \mathcal{B}} \sum_{i=1}^{N_s} \big\| T(\vf_i) - T(\vf^{\text{DFT}}_i) \big\|_2, \label{eqn:loss_f}\\
    \mathcal{L}_{\text{sup}} &= \lambda_E \mathcal{L}_E + \lambda_F \mathcal{L}_F + \lambda_S \mathcal{L}_S, \label{eqn:loss}
\end{align}
with $\mathcal{L}_S$ taking the same structure-level form as $\mathcal{L}_E$. Penalizing the Euclidean norm of each atom's force error rather than coordinate-wise differences makes $\mathcal{L}_F$ invariant to orientation. Energy and stress terms are averaged over structures in $\mathcal{B}$, whereas force errors are averaged over all atoms in the batch without per-structure normalization so that atoms in large and small systems carry equal weight. Sharing these batch-level denominators across all output heads weights each dataset's gradient contribution in proportion to its share of the batch.

\begin{figure*}
    \centering
    \includegraphics[width=0.85\linewidth]{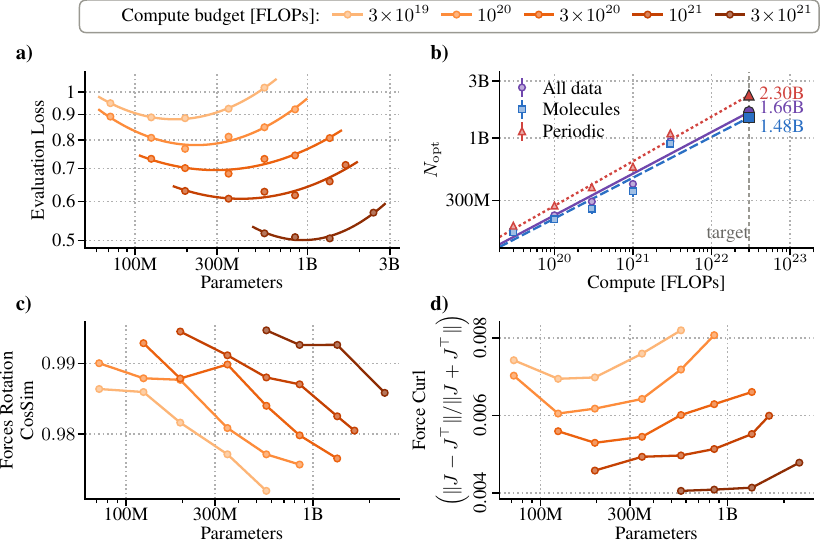}
    \caption{\textbf{Empirical laws guide model training.} We train models of varying sizes for different numbers of steps on \dataname. (a) For a fixed compute budget, evaluation loss follows a parabolic IsoFLOP curve, revealing an optimal tradeoff between model size and training steps. (b) The optimal model size follows a power law with compute, predicting an optimal size of $1.6$B parameters for our compute budget. Considering only periodic systems, the power law predicts a larger optimal model size of $2.3B$ parameters compared to the $1.5B$ predicted for molecules. (c) The average cosine similarity between forces predicted on differently rotated inputs improves with increased training resources. (d) The non-conservativeness of the predicted force field during direct force pre-training, measured by the ratio of the antisymmetric to symmetric components of the force Jacobian, decreases with increased training resources. The trends in (c) and (d) are noisier than the IsoFLOP curves in (a), as these properties are not directly optimized by the training objective. Interestingly, at a fixed compute budget, the smallest model among those tested achieves the highest force cosine similarity.}
    \label{fig:scaling}
    {\phantomsubcaption\label{fig:isoflop}}
    {\phantomsubcaption\label{fig:nopt}}
    {\phantomsubcaption\label{fig:scaling_cossim}}
    {\phantomsubcaption\label{fig:scaling_curl}}
\end{figure*}

\begin{figure*}
    \centering
    \includegraphics[width=0.85\linewidth]{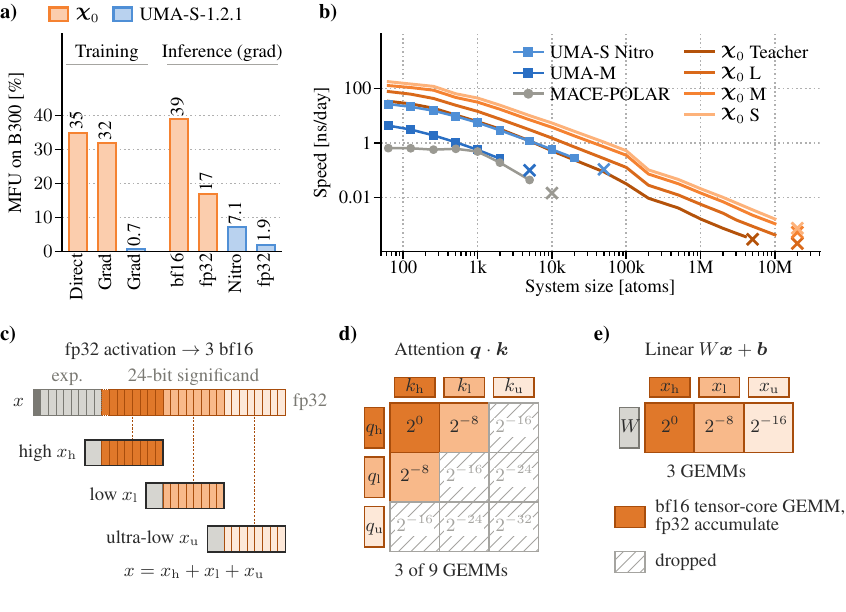}
    \caption{\textbf{\modelname efficiently leverages modern hardware during both training and inference.} a) We report Model FLOPs Utilization (MFU) during training and inference which measures what fraction of the hardware's maximum theoretical floating point operations is actually used by the model. \modelname is up to $50\times$ more effective at using modern hardware than UMA. As computing chips improve in performance, models that fully take advantage of modern hardware have the most to gain. b) We report MD simulation speed in ns / day using a $1$ fs timestep and gradient-based prediction on water droplets of increasing size. The \modelname students are $2.5-10\times$ faster than UMA-S-1.2 (Nitro), and the Teacher matches its speed. \modelname also fits over $100\times$ more atoms on one GPU than UMA and MACE-POLAR-L (crosses mark the first size that runs out of memory). c-e) Tensor cores are responsible for a large fraction of the throughput on modern hardware, but they require low precision formats. We write custom kernels to take advantage of these tensor cores. c) We split up a fp32 float into 3 bf16 values representing the high, low, and ultra low precision of the full fp32 value. d) While fully emulating the fp32 accuracy of the $q\cdot k$ activation in the attention operation requires 9 bf16 operations, we find that we can drop $6$ of the $9$ operations (keeping only high-high, and high-low computations) while maintaining accuracy and energy conservation. e) To maintain fp32 activation accuracy in linear layers, we keep all components of the previous activation while keeping the weights in bf16.} 
    \label{fig:kernels_and_speed}
    {\phantomsubcaption\label{fig:mfu}}
    {\phantomsubcaption\label{fig:speed}}
    {\phantomsubcaption\label{fig:three_bf16}}
    {\phantomsubcaption\label{fig:attention_bf16}}
    {\phantomsubcaption\label{fig:linear_bf16}}
\end{figure*}

\subsection{Empirical Laws to Guide Training}
\label{sec:empirical_laws}

Quantitative scaling relationships among macroscopic training variables, such as parameter count, dataset size, and validation loss, guide large-scale training across computer vision and natural language processing \citep{hoffmann2022trainingcomputeoptimallargelanguage, kaplan2020scalinglawsneurallanguage, zhai2022scalingvisiontransformers, gao2022scalinglawsrewardmodel}. In atomistic modeling, these empirical laws complement explicit physical priors \citep{kreiman2025transformersdiscovermolecularstructure, wood2026umafamilyuniversalmodels}: architectural symmetries can enforce exact properties such as rotational equivariance, while scaling laws predict how model accuracy and physical behavior improve with training compute.

Following prior work in other fields of ML~\citep{hestness2017deeplearningscalingpredictable, kaplan2020scalinglawsneurallanguage, hoffmann2022trainingcomputeoptimallargelanguage}, we train models across multiple parameter counts and step budgets on \dataname and evaluate validation loss at fixed FLOP budgets. Loss as a function of model size traces parabolic IsoFLOP curves (\Cref{fig:isoflop}), balancing model capacity against the number of training steps. Each IsoFLOP curve consists of training runs of equal total computation, with points on the left representing smaller models trained for more steps. Across compute budgets, the IsoFLOP minima follow a power law (\Cref{fig:nopt}) predicting an optimal size of roughly $1.6$B parameters at our $\mathcal{O}(10^{22})$-FLOP budget, which we adopt for the \modelname Teacher.

Separating the validation loss into periodic and non-periodic systems reveals distinct optimal model sizes at the same compute budget: non-periodic molecular loss favors a model below $1.5$B parameters, whereas periodic systems favor one above $2$B parameters. We attribute this divergence to two effects. First, the greater chemical diversity of OMol25 favors smaller models that process more training structures at fixed FLOPs, whereas more redundant periodic datasets benefit from the higher sample efficiency of larger models. Second, without explicit edge features, wider hidden states likely aid in resolving interactions across periodic images. Clarifying how periodicity and data diversity shape scaling exponents is an interesting question for future work.

We also examine scaling laws with respect to learned physical properties not explicitly enforced in the loss. \Cref{fig:scaling_cossim} and \Cref{fig:scaling_curl} show that both the learned equivariance, measured by a cosine similarity between rotated frames, and the conservativeness of the direct force prediction model (during pre-training), improve predictably with training resources. Although the power laws are noisier for these properties---they aren't being trained for directly in the loss function---these empirical laws allow predicting the learned physical behavior of a model, complementing the current prevailing paradigm of encoding those physical laws directly into models. We also emphasize that the total compute used in this work ($O(10^{22})$ FLOPs), is orders of magnitude less than that used in other fields of deep learning. Looking forward, as computation continues to become cheaper and data availability expands, we suspect similar empirical laws will play an increasingly important role in guiding atomistic model development.

\subsection{Model Distillation}
\label{sec:distillation}

Compute scaling laws (\Cref{sec:empirical_laws}) select a single model size that minimizes validation loss for our pre-training budget, whereas practical simulations demand models across a wide range of speed--accuracy operating points. Following standard practice in deep learning \citep{hinton2015distilling, romero2015fitnets, sanh2019distilbert, jiao2020tinybert} and recent MLIP distillation work \citep{kelvinius2023acceleratingmoleculargraphneural, amin2025towards, amin2026distillinglargescalemachinelearning}, we train this compute-optimal $1.62$B-parameter model as a Teacher and distill three smaller students covering the speed--accuracy frontier (\Cref{fig:overview} and \Cref{tab:chi0_model_sizes}): Large ($399$M), Medium ($153$M), and Small ($74$M). The students keep the Teacher's architecture and vary only in width, depth, and head count.

Students train on the same \dataname mixture and DFT labels as the Teacher, augmented by a feature-matching loss that aligns each student's final-layer atomic embeddings $\vh^{S}_i$ to the Teacher's embeddings $\vh^{T}_i$ through a learned linear projection $W$:
\begin{equation}
    \label{eqn:distill}
    \mathcal{L} = \mathcal{L}_{\text{sup}} + \lambda\, \frac{\sum_i \left\| W \vh^{S}_i - \vh^{T}_i \right\|_2^2}{\sum_i \left\| \vh^{T}_i - \bar{\vh}^{T} \right\|_2^2},
\end{equation}
summed over all atoms in the batch, with $\bar{\vh}^{T}$ denoting the batch mean Teacher embedding. Compared with DFT labels alone (one scalar energy per structure and three force components per atom), $\vh^{T}_i$ supplies a dense per-atom target summarizing local chemical environment. We discard $W$ after distillation (see \Cref{sec:distill_details} for training hyperparameters).

Supervising atomic embeddings accelerates student convergence and improves accuracy on ground-truth DFT targets rather than trading label fidelity for Teacher agreement. The distilled students retain most of the Teacher's accuracy at substantially higher inference speed (\Cref{fig:overview,fig:speed}). Moreover, \Cref{eqn:distill} depends only on per-atom representations, so alternative student architectures can in principle be distilled from our released Teacher weights without repeating large-scale pre-training.

For domain-specific simulations, a student can be specialized further via on-policy distillation: the student generates molecular dynamics trajectories on the system of interest, the Teacher relabels sampled frames with energies and forces, and the student is fine-tuned on those labels. Trajectory generation by the student concentrates supervision on the configurations actually visited during dynamics without requiring additional DFT calculations. This workflow is implemented in the ALCHEMI Toolkit \citep{nvalchemitoolkit}; we use it to specialize the Small model to liquid water for our billion-atom droplet simulation (\Cref{fig:large_bio_case}). The models can likewise be extended to a new level of theory with a lightweight fine-tune that adds an output head, optionally with low-rank adapters, while leaving the pre-trained weights unchanged; we add the r2SCAN, PBE+U, and dispersion-free heads in this way (\Cref{sec:extra_heads}).

\subsection{Efficient Implementation on Modern Hardware}
\label{sec:kernels}

Modern GPUs deliver most of their arithmetic throughput through tensor cores operating on dense, regular blocks of low-precision numbers. Graph-based MLIPs utilize this hardware poorly due to irregular neighbor-list gather--scatter indexing and the sensitivity of gradient-derived forces to low-precision rounding. \modelname avoids both bottlenecks through dense Transformer execution and custom multi-component numerical kernels.

\paragraph*{Dense, static execution.} Since \modelname has no explicit graph, forward and backward passes consist mainly of dense matrix multiplications and attention over atomic tokens. Variable-size structures are packed into fixed-shape batches so every step runs an identical operator graph, enabling end-to-end CUDA graph capture and replay. Operations specific to atomistic geometry, including the periodic attention bias in \Cref{eqn:bias}, run in a small set of fused GPU kernels shared between training and inference.

\paragraph*{Precision and tensor-core kernels.} While storing weights in bf16 preserves model accuracy, computing activations in plain bf16 increases numerical force errors by roughly three orders of magnitude relative to fp32 and induces energy drift during NVE molecular dynamics. To retain fp32 activation precision on bf16 tensor cores, we represent each fp32 activation \emph{exactly} as a sum of three bf16 values (\Cref{fig:three_bf16}) and evaluate matrix products as sums of bf16 tensor-core operations: all three products in linear layers (where each weight is a single bf16 value) and the six largest of the nine pairwise products in attention (\Cref{fig:attention_bf16} and \Cref{fig:linear_bf16}). This decomposition, which we refer to as high-precision mode, recovers fp32 force accuracy and keeps NVE energy drift near $10^{-6}$ eV/atom/ps. When only single-point energies or forces are needed and strict energy conservation is unnecessary, the same weights can be evaluated in standard bf16 arithmetic for a $12$--$90\%$ speedup depending on model size.

\paragraph*{Scaling across system sizes.} Attention weights vanish identically beyond $r_c$, so applying attention in blocks for large systems achieves linear scaling and leaves predictions unchanged. Small systems use dense all-pairs attention, while larger systems evaluate sparse attention over atom pairs within $r_c$ at $\mathcal{O}(N)$ cost. Beyond single-GPU memory, spatial domain decomposition across GPUs is handled via the ALCHEMI Toolkit \citep{nvalchemitoolkit}. At the largest scale, we run dynamics of a one-billion-atom water droplet on a single 72-GPU NVIDIA GB300 NVL72 rack, about $14$ million atoms per GPU (\Cref{fig:large_bio_case}).

\paragraph*{Training throughput.} We pre-train \modelname on $32$ NVIDIA B300 GPUs with Megatron-Core \citep{shoeybi2019megatron}. Each training step processes roughly $640{,}000$ atoms in $0.3$ s, completing the two-million-step Teacher run in about one week. Dense Transformer matrix multiplications dominate runtime, sustaining a Model FLOPs Utilization (MFU) of $35\%$ of peak bf16 throughput (see \Cref{fig:mfu}).

\section{Discussion, Findings for the Community, and Failure Modes for MLIPs}
\label{sec:disc}

Atomistic models are increasingly capable of tackling a wide range of scientific tasks. \modelname demonstrates that systematically scaling training resources can yield a single set of weights that efficiently leverages modern hardware and establishes a new frontier of speed and accuracy. Our results also suggest that this approach will become increasingly advantageous as atomistic datasets and computational resources continue to grow. Today, \modelname already outperforms models built around explicit inductive biases on diverse-data benchmarks, while matching or exceeding them on the remaining evaluations where data is more limited. We expect these advantages to grow as the field scales training resources, further highlighting the importance of systematic approaches to computation, data, and architecture that can guide resource allocation and predict model performance. Our study also reveals several important findings and failure modes that warrant discussion within the community. Although some of these themes are already discussed in the community, we reiterate them here to continue the discussion.

\paragraph*{Data matters.} Data quality and diversity are among the most important factors determining the downstream utility of an atomistic model. Newer datasets with greater chemical diversity provide richer learning signals \citep{levine2026openmolecules2025omol25, sahoo2026oc25, allam2025aqcat25} than many older datasets, particularly in materials and catalysis, which often consist of geometry relaxations and consequently contain highly correlated structures~\cite{kreiman2026understanding}. When sufficient chemical diversity is available, as in OC25 and OMol25, learning the underlying potential energy surfaces becomes the primary challenge. In this regime, expressive architectures that scale effectively with computation can achieve strong performance (\Cref{fig:omol_leaderboard}, \Cref{fig:adsorption_oc25}). Conversely, when data is limited, as in inorganic bulk materials, models struggle regardless of architecture, resulting in particularly large errors relative to experiment (see \Cref{fig:matcalc}). These findings suggest that the greatest gains will come from improving data quality and diversity, especially for bulk materials, alongside developing methods that better align simulations with experimental observations.  

As data and compute expand, the relative advantage of approaches that can efficiently scale training resources is likely to grow. Our results indicate that the field can increasingly benefit from principled frameworks for scaling training, efficient use of modern hardware, and expressive architectures capable of modeling increasingly complex physical behavior---without requiring increasingly elaborate architectural priors to achieve strong performance.

\paragraph*{Challenging evaluations provide a north star to aim for.} Downstream evaluations inform the entire training process and are essential for driving progress. Given the growing capabilities of atomistic models, \emph{MLIPs are ready for challenging, diverse experimental benchmarks}. Experimental evaluations directly expose shortcomings across the training pipeline, including errors in the reference level of theory, and provide the clearest measure of downstream utility. In contrast, overreliance on computational benchmarks risks optimizing models for the wrong signal.

The Matbench Discovery \citep{Riebesell2025} leaderboard illustrates this challenge. The benchmark is largely saturated, with only marginal differences between leading models, despite substantial errors in predicting experimental outcomes \citep{liu2026matcalcworkflowharnessmaterials}. Some leading models are now explicitly described as being ``informed'' by the test sets, while the reference labels themselves are unreliable for materials near the stability boundary. Rerunning DFT with a similar functional, or even the same functional using different initializations or software, can reverse the predicted stability of roughly half the structures within $10$ meV/atom of the convex hull. Furthermore, model-driven geometry relaxations can identify lower-energy minima than the DFT reference structures, as verified by subsequent DFT calculations. We observe the same issue in the relaxation tasks of the OMol25 leaderboard. Consequently, many of the reported RMSD and MAE errors reflect inaccuracies in the reference labels rather than deficiencies in the models; indeed, removing structures near the stability boundary leaves the top 20 models with nearly identical metrics.

These findings highlight a fundamental limitation of computational benchmarks, particularly those based on geometry relaxations: they can measure agreement with imperfect reference labels rather than physical accuracy. Newer computational benchmarks \citep{chiang2025mliparenaadvancingfairness, gawkowski2026dynamatendtoendbenchmarkingfoundation} with higher-level reference methods and evaluations based on energy differences between off-equilibrium structures can mitigate some of these issues. However, experimental measurements remain the most promising direction for evaluating the practical utility of MLIPs \citep{nelson2026bridgingsimulationtoexperimentgapgenerative, weber2025efficientlongrangemachinelearning, liu2026matcalcworkflowharnessmaterials, Liang2025, Rua2025, Loew2025, póta2025thermalconductivitypredictionsfoundation}. Developing challenging, diverse experimental benchmarks will be essential for distinguishing meaningful advances and guiding the next generation of atomistic models.

\section{Conclusion}

We introduce \modelname, a framework for systematically scaling data-driven atomistic modeling. By deriving empirical laws that characterize dataset difficulty and the trade-off between model size and training steps, and building on an efficient, graph-free architecture, we developed a model that uses a single set of weights to push the speed–accuracy frontier across molecular, catalytic, and materials evaluations. These results demonstrate the potential of scaling atomistic modeling through principled choices of data, compute, and model architecture. As data and computational resources continue to expand, leveraging them systematically and efficiently will likely play an increasingly important role.

Our study also highlights several broader themes in atomistic machine learning. In particular, bulk materials modeling remains constrained by limited data, while MLIPs are increasingly ready to be evaluated on challenging and diverse experimental benchmarks. Progress will require not only scaling models and training resources, but also improving the quality and diversity of available data and developing evaluations that better reflect real-world utility. We hope \modelname offers a forward-looking perspective on how atomistic modeling can continue to scale and evolve, and we look forward to working with the community to push the frontier of data-driven atomistic modeling.

\paragraph*{Acknowledgments.} We would like to thank Sanjeev Raja, Ishan Amin, Yue Jian, Ivan Kuang, Boyu Qie, Theo Sternlieb, Nithin Chalapathi, Yiheng Du, Kai Nelson, Lucas Aschenbach, and the members of the ASK lab for helpful feedback and discussions on earlier versions of this work. We also would like to thank Justin Smith, Sam Blau, Dallas Foster, Sanjay Choudhry, Ying Shi Teh, Zhuotao Jin, Sara Schumacher, and Bruce McGowan from NVIDIA. This material is based upon work supported by the U.S. Department of Energy, Office of Science, Office of Advanced Scientific Computing Research, via the RAPIDS Institute under the Scientific Discovery through Advanced Computing (SciDAC) program. This work was partially funded by the Office of Science, Office of Basic Energy Sciences in the Chemical Sciences, Geosciences, and Biosciences subprogram at Lawrence Berkeley National Laboratory under contract \#DE-AC02-05CH11231. This research used resources of the National Energy Research Scientific Computing Center (NERSC), a Department of Energy User Facility using NERSC award ASCR-ERCAP0037412.

\clearpage
\bibliography{references}%

\clearpage
\appendix
\renewcommand{\dbltopfraction}{0.85}
\onecolumngrid
\begin{table*}[t]
\centering
\small
\setlength{\tabcolsep}{4.5pt}
\begin{tabular}{lcccccccc}
\toprule
Model & Conf. & Prot. & Lig. strain & IE/EA & Spin gap & Dist. scaling & Lig. pocket & Avg. rank \\
 & [meV] & [meV] & [meV] & [meV] & [meV] & [meV] & [meV] &  \\
\midrule
\modelname{} T & \underline{3.15} & \textbf{8.45} & 3.79 & \textbf{103} & \textbf{138} & \underline{13.4} & \textbf{15.9} & \textbf{1.7} \\
\modelname{} L & 4.99 & \underline{13.0} & 4.53 & \underline{116} & \underline{156} & 17.4 & 22.4 & \underline{3.7} \\
\modelname{} M & 7.08 & 16.2 & 6.30 & 147 & 192 & 21.8 & 40.5 & 5.7 \\
\modelname{} S & 8.86 & 26.4 & 8.20 & 182 & 242 & 29.1 & 82.3 & 8.1 \\
\midrule
UMA-M-1.1 & \textbf{2.53} & 18.5 & \textbf{2.96} & 136 & 335 & 138 & 76.8 & 5.3 \\
UMA-S-1.2 & 3.74 & 18.9 & 4.36 & 177 & 247 & 32.2 & 66.6 & 6.3 \\
\midrule
AllScAIP-md-d & 4.98 & 16.1 & 4.15 & 143 & 351 & \textbf{10.1} & 29.5 & 4.7 \\
eSEN-md-d & 3.57 & 15.0 & \underline{3.11} & 146 & 304 & 110 & 64.2 & 5.0 \\
PET-OMol-L & 3.98 & 20.5 & 3.53 & 178 & 220 & 264 & 187 & 7.3 \\
GemNet-OC-r12 & 12.1 & 31.6 & 8.38 & 177 & 374 & 77.1 & \underline{19.4} & 8.6 \\
MACE-POLAR-1-L & 9.23 & 29.1 & 9.11 & 319 & 447 & 17.9 & 164 & 9.6 \\
\bottomrule
\end{tabular}
\caption{\textbf{OMol25 leaderboard results.} Energy MAE per task (lower is better; best in bold, second best underlined). Avg.\ rank is the mean rank across the seven tasks among the models shown ($1 = \text{best}$). Each \modelname entry corresponds to the single run submitted to the leaderboard. Models in the bottom block are trained only on OMol25, whereas UMA and \modelname are trained jointly across multiple chemical domains.}
\label{tab:omol_leaderboard}
\end{table*}

\begin{table*}[t]
\centering
\small
\setlength{\tabcolsep}{4.5pt}
\begin{tabular}{lcccccc}
\toprule
 & \multicolumn{2}{c}{OMC head} & \multicolumn{2}{c}{OMol head} & \multicolumn{2}{c}{OMol head + D4rev} \\
\cmidrule(lr){2-3}\cmidrule(lr){4-5}\cmidrule(lr){6-7}
Model & $E_{\mathrm{latt}}$ & $V$ & $E_{\mathrm{latt}}$ & $V$ & $E_{\mathrm{latt}}$ & $V$ \\
 & [kcal/mol] & [\%] & [kcal/mol] & [\%] & [kcal/mol] & [\%] \\
\midrule
\modelname{} T & \underline{2.07} & \underline{4.00} & 1.95 & 7.60 & \underline{0.98} & 5.29 \\
\modelname{} L & 2.70 & 4.08 & \underline{1.48} & \textbf{7.42} & \textbf{0.95} & \underline{5.08} \\
\modelname{} M & 2.85 & 4.33 & 1.66 & 7.76 & 0.99 & 5.32 \\
\modelname{} S & 3.14 & 4.46 & 2.20 & \underline{7.59} & 1.02 & \textbf{4.86} \\
\midrule
UMA-S-1.2.1 & 7.66 & \textbf{2.05} & 2.55 & 7.79 & 1.05 & 5.17 \\
UMA-M-1.1 & \textbf{1.94} & 5.12 & 3.01 & 7.84 & -- & -- \\
MACE-POLAR-1-L & -- & -- & \textbf{1.30} & 7.95 & -- & -- \\
\bottomrule
\end{tabular}
\caption{\textbf{X23b molecular crystal results.} Lattice-energy MAE ($E_{\mathrm{latt}}$, kcal/mol) and relaxed cell-volume MAPE ($V$, \%) against experimental references from X23b \citep{Dolgonos2019} (best in bold, second best underlined).}
\label{tab:x23b}
\end{table*}

\twocolumngrid

\section{Further Evaluations}

\begin{figure*}[t]
    \centering
    \includegraphics[width=\linewidth]{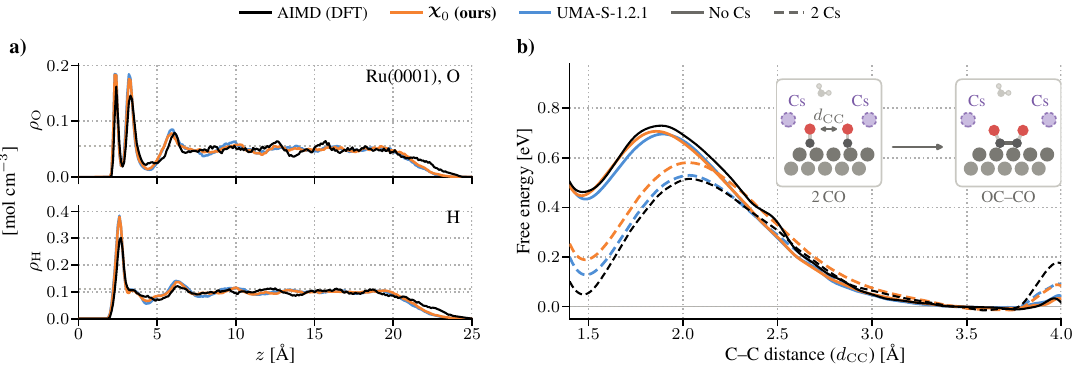}
    \caption{\textbf{Molecular dynamics and free energy estimation at solid--liquid interfaces.} (a) Axial oxygen ($\rho_{\mathrm{O}}$) and hydrogen ($\rho_{\mathrm{H}}$) molar density profiles at a solvated metal interface from $100$\,ps NVT trajectories at $298$\,K, compared against AIMD \citep{DomnguezFlores2024}. (b) Free energy profiles for $\mathrm{CO}$ dimerization into adsorbed $\mathrm{OCCO}$ on solvated $\mathrm{Cu}(100)$ as a function of $\mathrm{C}$--$\mathrm{C}$ distance $d_{\mathrm{CC}}$, sampled via metadynamics at $300$\,K with zero or two $\mathrm{Cs}$ cations and compared against the AIMD reference of \citet{Kristoffersen2021}.}
    \label{fig:catalysis_md}
\end{figure*}
\begin{table*}[t]
\centering
\small
\setlength{\tabcolsep}{4.5pt}
\begin{tabular}{lcccc}
\toprule
 & \multicolumn{3}{c}{OC25 adsorption MAE [meV]} & Reaction barrier \\
\cmidrule(lr){2-4}
Model & Solvent & Vacuum & Pseudo-solv. & MAE [meV] \\
\midrule
\modelname{} T & \textbf{51} & \textbf{65} & \textbf{51} & \textbf{34.1} \\
\modelname{} L & 63 & 79 & \underline{59} & 45.1 \\
\modelname{} M & 87 & 103 & 70 & \underline{43.2} \\
\modelname{} S & 106 & 124 & 89 & 66.7 \\
\midrule
UMA-S-1.1 (OC20 head) & 520 & 407 & 169 & -- \\
UMA-S-1.1 (OC25 ft) & \underline{53} & 147 & 136 & -- \\
UMA-S-1.2.1 & 56 & 116 & 104 & 57.6 \\
eSEN-md-d & 54 & \underline{70} & 65 & -- \\
\bottomrule
\end{tabular}
\caption{\textbf{Catalysis evaluations.} MAE against DFT for OC25 adsorption energies in solvent and vacuum, the resulting pseudo-solvation energy, and forward activation barriers from CI-NEB calculations on solvated surface bond-cleavage reactions (best in bold, second best underlined).}
\label{tab:catalysis}
\end{table*}

This appendix provides numerical breakdowns and simulation protocols for the evaluations in the main text, covering molecules (\Cref{sec:more_mols}), solid--liquid interfaces (\Cref{sec:more_catalysis}), bulk materials (\Cref{sec:more_mat}), and validation splits of the pre-training corpus (\Cref{sec:val_all}).

\subsection{Molecular Evaluations}
\label{sec:more_mols}

\Cref{tab:omol_leaderboard,tab:x23b,tab:ccsd_benchmarks} report detailed molecular and molecular-crystal results. On the OMol25 leaderboard (\Cref{tab:omol_leaderboard}), all evaluations use the conservative models with the $\omega$B97M-V head in high-precision mode (\Cref{sec:kernels}). For geometry-optimization tasks (conformers, protonation, and ligand strain), we follow the official leaderboard protocol using LBFGS with a $0.01$\,eV/\AA{} force threshold and at most $500$ steps.

\Cref{tab:x23b} gives the lattice-energy and cell-volume errors on the X23b molecular crystal benchmark \citep{Dolgonos2019} shown in \Cref{fig:omc_x23}, comparing the PBE-based OMC head, the $\omega$B97M-V OMol head, and the dispersion-free $\omega$B97M head paired with D4rev. Each crystal is relaxed from its experimental structure, optimizing atomic positions and the cell under the space-group symmetry of the input with BFGS until the maximum force falls below $0.001$\,eV/\AA{}, and the isolated molecule is relaxed in vacuum to the same threshold. The lattice energy is the difference between the crystal energy per molecule and the energy of the isolated molecule, and the volume error is measured against the experimental cell.

\paragraph*{Liquid and electrolyte densities.} For the densities in \Cref{fig:liquid_density}, we start from the equilibrated simulation boxes of the $62$ organic liquids of \citet{weber2025efficientlongrangemachinelearning} and the $16$ electrolyte boxes of \citet{amin2026distillinglargescalemachinelearning}, which contain about $1{,}000$ and $2{,}700$--$3{,}700$ atoms, respectively. Each liquid is equilibrated for $50$\,ps in the NVT ensemble and then simulated for $1$\,ns in the NPT ensemble at $1$\,atm and the temperature of the experimental measurement, using an isotropic Martyna--Tobias--Klein barostat with a Nos\'e--Hoover chain thermostat (time constants of $500$\,fs and $50$\,fs) and a $1$\,fs timestep. Electrolytes are simulated in the same way at $298.2$\,K. The reported density is the mean over the last $500$\,ps, and we estimate its standard error from ten equal blocks. The UMA-S-1.2.1 baselines are our own simulations with the same protocol. All \modelname simulations use conservative models in high-precision mode, with stresses obtained by differentiating the energy with respect to cell strain (\Cref{sec:head_details}).

\begin{table*}[t]
\centering
\scriptsize
\setlength{\tabcolsep}{2.0pt}
\resizebox{\textwidth}{!}{%
\begin{tabular}{@{}lccccccccccccc@{}}
\toprule
 & \multicolumn{5}{c}{r2SCAN (MAE)} & \multicolumn{8}{c}{Experiment (MedAE)} \\
\cmidrule(lr){2-6}\cmidrule(lr){7-14}
Model & $E_f$ & $d_{\mathrm{fp}}$ & $C_p$ & $\kappa_L$ & $E_{\mathrm{ads}}$ & $\Delta H_f$ & $a$ & $\alpha_V$ & $K_T$ & $\gamma$ & $\kappa$ & $K$ & $G$ \\
 & [meV/at.] & & [J/mol/K] & [$\log_{10}$] & [eV] & [meV/at.] & [\AA] & [ppm/K] & [GPa] & & [$\log_{10}$] & [GPa] & [GPa] \\
\midrule
\modelname{} T & \underline{26.2} & \underline{0.112} & 0.154 & \textbf{0.0969} & \textbf{0.0780} & 62.0 & 0.0216 & 6.34 & 9.57 & 0.445 & 0.0979 & \textbf{2.68} & 2.14 \\
\modelname{} L & \textbf{22.4} & \textbf{0.0998} & 0.177 & \underline{0.107} & \underline{0.107} & \underline{61.1} & 0.0234 & 6.68 & 10.8 & 0.383 & 0.0957 & 4.26 & \underline{2.02} \\
\modelname{} M & \underline{26.2} & 0.115 & 0.242 & 0.116 & 0.108 & \textbf{60.4} & 0.0221 & 6.86 & \textbf{8.82} & 0.451 & 0.106 & 3.91 & \textbf{1.50} \\
\modelname{} S & 29.3 & 0.114 & 0.215 & 0.154 & 0.113 & 62.8 & \underline{0.0211} & 8.76 & 9.22 & 0.718 & \underline{0.0939} & 4.44 & 2.45 \\
\midrule
UMA-S-1.2.1 FT r2SCAN~\citep{wood2026umafamilyuniversalmodels} & 105 & 0.261 & \textbf{0.0599} & 0.116 & 0.350 & 86.2 & 0.0241 & \textbf{3.84} & 9.04 & \underline{0.208} & \textbf{0.0910} & \underline{2.81} & 2.78 \\
MACE-MatPES-r2SCAN~\citep{batatia_mace_2023, kaplan2025foundationalpotentialenergysurface} & 47.9 & 0.219 & \underline{0.141} & 0.159 & 0.350 & 67.0 & \textbf{0.0192} & \underline{5.67} & \underline{8.89} & 0.286 & 0.123 & 5.24 & 3.30 \\
TensorNet-MatPES-r2SCAN~\citep{simeon2023tensornetcartesiantensorrepresentations, kaplan2025foundationalpotentialenergysurface} & 66.0 & 0.209 & 0.207 & 0.173 & 0.320 & 75.1 & 0.0255 & 6.51 & 9.47 & 0.250 & 0.130 & 4.60 & 2.76 \\
QET-MatPES-r2SCAN~\citep{ko2026linearscalingchargeawarefoundationpotential} & 59.6 & 0.202 & 0.227 & 0.141 & 0.387 & 74.6 & 0.0227 & 7.64 & 11.0 & 0.284 & 0.131 & 5.19 & 2.48 \\
GRACE-3L-MatPES-r2SCAN~\citep{Lysogorskiy2026} & 43.7 & 0.177 & 0.209 & 0.125 & 0.227 & 65.5 & 0.0265 & 5.86 & 12.5 & \textbf{0.196} & 0.119 & 6.18 & 2.19 \\
\bottomrule
\end{tabular}%
}
\caption{\textbf{MatCalc r2SCAN and experimental evaluations.} Per-property errors on MatCalc \citep{liu2026matcalcworkflowharnessmaterials} (best in bold, second best underlined). Baseline values are those of the MatCalc leaderboard as of December 15, 2026. The r2SCAN targets report MAE for formation energy ($E_f$), structure-matcher fingerprint distance ($d_{\mathrm{fp}}$), constant-pressure heat capacity ($C_p$), lattice thermal conductivity ($\kappa_L$), and surface adsorption energy ($E_{\mathrm{ads}}$). Experimental targets report median absolute error (MedAE) for formation enthalpy ($\Delta H_f$), lattice parameter ($a$), volumetric thermal expansion ($\alpha_V$), isothermal bulk modulus ($K_T$), Gr\"uneisen parameter ($\gamma$), thermal conductivity ($\kappa$), and bulk ($K$) and shear ($G$) moduli.}
\label{tab:materials}
\end{table*}

\begin{table*}[t]
\centering
\scriptsize
\setlength{\tabcolsep}{3.0pt}
\begin{tabular}{@{}llrrrrrrrrrrrrrrrr@{}}
\toprule
 & & & \multicolumn{5}{c}{Energy per atom [meV/atom]} & \multicolumn{5}{c}{Total energy [meV]} & \multicolumn{5}{c}{Forces [meV/\AA]} \\
\cmidrule(lr){4-8}\cmidrule(lr){9-13}\cmidrule(lr){14-18}
Dataset & Split & Structures & T & L & M & S & UMA & T & L & M & S & UMA & T & L & M & S & UMA \\
\midrule
OMol25 & val, all & 2{,}762{,}021 & \textbf{0.45} & 0.54 & 0.73 & 0.99 & 0.73 & \textbf{23.2} & 29.6 & 42.6 & 62.5 & 44.2 & \textbf{4.9} & 6.3 & 8.5 & 11.2 & 7.7 \\
 & metal complexes & 192{,}537 & \textbf{1.50} & 1.67 & 1.99 & 2.33 & 2.02 & \textbf{85.0} & 95.5 & 115 & 136 & 116 & \textbf{20.8} & 23.7 & 27.9 & 32.0 & 27.8 \\
 & electrolytes & 1{,}700{,}213 & \textbf{0.36} & 0.46 & 0.63 & 0.88 & 0.66 & \textbf{18.9} & 25.4 & 37.8 & 55.9 & 43.9 & \textbf{4.5} & 5.9 & 8.1 & 10.8 & 7.6 \\
 & biomolecules & 607{,}622 & \textbf{0.11} & 0.15 & 0.25 & 0.42 & 0.19 & \textbf{18.6} & 24.5 & 40.0 & 69.7 & 30.7 & \textbf{2.5} & 3.6 & 5.4 & 7.7 & 4.0 \\
 & neutral organics & 28{,}266 & \textbf{0.38} & 0.57 & 0.87 & 1.27 & 0.72 & \textbf{9.9} & 16.0 & 24.1 & 36.1 & 20.2 & \textbf{6.5} & 9.4 & 13.9 & 18.9 & 10.5 \\
\addlinespace
OPoly26 & val & 201{,}865 & \textbf{0.08} & 0.09 & 0.13 & 0.17 & 0.13 & \textbf{10.2} & 13.4 & 19.3 & 25.7 & 16.1 & \textbf{3.3} & 4.3 & 6.1 & 7.9 & 3.6 \\
\addlinespace
OMat24 & val & 888{,}591 & \textbf{11.81} & 12.54 & 13.74 & 15.09 & 16.86 & \textbf{183} & 191 & 208 & 227 & 268 & 62.6 & 63.0 & 69.2 & 75.3 & \textbf{62.3} \\
\addlinespace
OC20 & val ID & 999{,}866 & \textbf{0.96} & 1.33 & 1.87 & 2.42 & \textbf{0.96} & \textbf{67.0} & 93.8 & 133 & 171 & 71.2 & 22.2 & 26.6 & 33.3 & 38.6 & \textbf{21.5} \\
 & val OOD-both & 999{,}944 & 1.51 & 1.81 & 2.42 & 3.05 & \textbf{1.33} & 127 & 152 & 202 & 257 & \textbf{113} & 28.8 & 32.1 & 39.3 & 44.7 & \textbf{25.9} \\
\addlinespace
OC22 & val ID & 287{,}126 & 2.11 & 2.94 & 4.31 & 6.57 & \textbf{1.75} & 158 & 219 & 321 & 491 & \textbf{133} & \textbf{42.4} & 47.3 & 57.0 & 65.0 & 43.8 \\
 & val OOD & 301{,}891 & \textbf{3.78} & 4.81 & 6.60 & 8.98 & 4.26 & \textbf{301} & 375 & 507 & 682 & 343 & \textbf{49.7} & 53.3 & 64.2 & 70.0 & 52.2 \\
\addlinespace
OC25 & val & 203{,}630 & \textbf{0.41} & 0.66 & 1.00 & 1.23 & 0.73 & \textbf{56.6} & 91.8 & 138 & 169 & 101 & \textbf{12.6} & 17.3 & 23.6 & 28.6 & 14.9 \\
\addlinespace
ODAC25 & val & 791{,}618 & \textbf{0.75} & 0.79 & 0.91 & 1.05 & 6.51 & \textbf{149} & 157 & 182 & 206 & 1337 & \textbf{6.8} & 7.9 & 9.7 & 10.4 & 17.6 \\
\addlinespace
OMC25 & val & 1{,}386{,}816 & \textbf{1.17} & 1.20 & 1.27 & 1.34 & 1.31 & \textbf{120} & 125 & 133 & 142 & 134 & \textbf{4.0} & 5.4 & 7.5 & 9.4 & \textbf{4.0} \\
\addlinespace
MatPES r2SCAN & val & 19{,}327 & \textbf{15.31} & 24.05 & 19.54 & 26.95 & --- & \textbf{96.9} & 157 & 126 & 182 & --- & \textbf{67.1} & 78.4 & 86.2 & 98.7 & --- \\
\bottomrule
\end{tabular}
\caption{\textbf{Validation errors on the training datasets.} Per-atom energy, total energy, and force MAEs for the four conservative \modelname models (T, L, M, S) and UMA-S-1.2.1 (UMA) across the official validation splits of \dataname, evaluated with the corresponding dataset head or task (best per row in bold). All values come from unweighted structure-level averages over the full split, with UMA evaluated in TF32 via \texttt{fairchem}.}
\label{tab:val_all}
\end{table*}

\Cref{tab:ccsd_benchmarks} compiles single-point results across $95$ coupled-cluster, quantum Monte Carlo, and experimental benchmarks. Absolute errors remain large on several subsets, for two distinct reasons: on some tasks, the $\omega$B97M-V training functional itself disagrees with coupled-cluster theory, whereas on high-spin and multiply charged systems (such as ionization potentials and self-interaction benchmarks), the models incur larger errors than the underlying DFT reference, consistent with the larger errors on the IE/EA and spin-gap tasks in \Cref{tab:omol_leaderboard}.

\subsection{Dynamics at Solid--Liquid Interfaces}
\label{sec:more_catalysis}

\Cref{tab:catalysis} lists the OC25 adsorption, pseudo-solvation, and climbing-image NEB reaction-barrier errors corresponding to \Cref{fig:catalysts_evals}. To test dynamical behavior at solid--liquid interfaces, we also run unbiased NVT molecular dynamics and biased metadynamics with \modelname and UMA-S-1.2.1 using their OC25 heads (\Cref{fig:catalysis_md}). Because analytical dispersion was subtracted from the OC25 training targets (\Cref{tab:dataset_map}), we add zero-damped RPBE-D3 energies and forces back to \modelname at inference.

For unbiased dynamics, we simulate $144$ explicit water molecules over a five-layer $6\times 6$ metal slab with the bottom two metal layers fixed, integrating with a $1$\,fs timestep under a Langevin thermostat at $298$\,K for $5$\,ps of equilibration and $100$\,ps of production. Axial density profiles are histogrammed in $0.1$\,\AA{} bins along the surface normal relative to the instantaneous mean height of the top metal layer, applying the same analysis to the reference AIMD trajectories \citep{DomnguezFlores2024}. The reference AIMD uses a screened dispersion correction inside the metal slab whereas OC25 uses unscreened D3, so part of the difference between the curves comes from the underlying potentials. Even so, the explicit water and ion structures in OC25 are needed to capture interfacial water layering: as shown by \citet{sahoo2026oc25}, the vacuum-trained OC20 head of UMA-S-1.1 misses key solvation peaks that OC25-trained models recover.

\begin{table*}[t]
  \centering
  \setlength{\tabcolsep}{6pt}
  \begin{tabular}{@{}lrrrrr@{}}
    \toprule
    & \multicolumn{2}{c}{Active parameters (M)} & & & \\
    \cmidrule(lr){2-3}
    Model & Molecular & Periodic & Depth & Width & Attn. heads \\
    \midrule
    \modelname~\textbf{Teacher} & 1,622.74 & 1,368.85 & 20 & 2,048 & 24 \\
    \modelname~\textbf{Large} & 398.92 & 333.78 & 12 & 1,280 & 16 \\
    \modelname~\textbf{Medium} & 153.09 & 134.09 & 8 & 1,024 & 8 \\
    \modelname~\textbf{Small} & 74.13 & 62.46 & 6 & 768 & 8 \\
    \bottomrule
  \end{tabular}
  \caption{\textbf{\modelname model sizes.} Large, Medium, and Small are distilled from the Teacher and differ only in depth, width, and attention head count. Active parameters count the weights used in a single forward pass (backbone, one output head, and one dataset embedding, with any LoRA adapter merged). Periodic systems mask out the long-range attention heads (\Cref{sec:attn_details}) and therefore use fewer active parameters than molecules.}
  \label{tab:chi0_model_sizes}
\end{table*}

For free energy estimation (\Cref{fig:catalysis_md}b), we follow the small-cell metadynamics setup of \citet{Kristoffersen2021} (and \citet{sahoo2026oc25}), simulating a $3\times 4$ $\mathrm{Cu}(100)$ slab ($48$ $\mathrm{Cu}$ atoms, bottom $24$ fixed) with $30$ water molecules, two adsorbed $\mathrm{CO}$ molecules, and either zero or two $\mathrm{Cs}$ atoms. Starting from a shared initial configuration, trajectories are integrated with a $1$\,fs timestep under a Nos\'e--Hoover thermostat at $300$\,K while biasing the $\mathrm{C}$--$\mathrm{C}$ distance to sample coupling into an adsorbed $\mathrm{OCCO}$ dimer. Free energy curves are reconstructed from the negative time-averaged bias using the estimator and reference convention of \citet{Kristoffersen2021}. Because the AIMD curve is itself subject to finite-sampling uncertainty from slow water reorganization and cation motion \citep{sahoo2026oc25}, agreement with it reflects consistency with a finite-time DFT reference rather than a converged equilibrium free energy; qualitatively, both models reproduce the barrier reduction induced by $\mathrm{Cs}$ promotion.

\subsection{Materials Evaluations}
\label{sec:more_mat}

\Cref{tab:materials} provides the per-property MatCalc breakdown plotted in \Cref{fig:matcalc}. We evaluate the conservative \modelname models with the r2SCAN (MatPES) head and no dispersion correction in high-precision mode, using the default settings of the MatCalc benchmark suite \citep{liu2026matcalcworkflowharnessmaterials}. Predicted forces and stresses are symmetrized over the point group of the input structure (identified within a $10^{-5}$\,\AA{} tolerance) so that crystal symmetry is preserved throughout geometry relaxations and phonon calculations.

\subsection{Validation Errors on the Training Datasets}
\label{sec:val_all}

\Cref{tab:val_all} reports energy and force MAEs for the four conservative \modelname models and UMA-S-1.2.1 across the official validation splits of \dataname. We evaluate each split in high-precision mode with its matching dataset head, taking unweighted averages over structures from a single forward pass per structure (except OMol25, where we reuse our eight-rotation leaderboard predictions). UMA-S-1.2.1 is evaluated on the identical structures via \texttt{fairchem} with the matching dataset task.

\section{Model Details}
\label{sec:details_model}

\Cref{tab:chi0_model_sizes} lists the dimensions and active parameter counts of the Teacher and three distilled students, which share the same architecture and differ only in depth, width, and attention head count.

\subsection{Embedding Layer}
\label{sec:emb_layer}

\begin{table*}[t]
\centering
\scriptsize
\setlength{\tabcolsep}{3.5pt}
\resizebox{\textwidth}{!}{%
\begin{tabular}{@{}llrrrrrllrrrl@{}}
\toprule
 & & & & & \multicolumn{2}{c}{Normalizer [eV/atom]} & & & \multicolumn{3}{c}{Loss weight} & \\
\cmidrule(lr){6-7}\cmidrule(lr){10-12}
Dataset & Subset & $w$ & $N$ [M] & Atoms [\%] & $\mu_d$ & $\sigma_d$ & Labels & Head & $\lambda_E$ & $\lambda_F$ & $\lambda_S$ & Trained in \\
\midrule
OMol25~\citep{levine2026openmolecules2025omol25} & biomolecules      & 50  & 7.83 & 6.87 & 0.2677 & 0.2563 & $\omega$B97M-V & $\omega$B97M-V & 2 & 4 & 0.01 & pre-training \\
        & community         & 50  & 52.56 & 9.29 &        &        & &                &   &   &      & \\
        & electrolytes      & 60  & 21.31 & 15.83 &        &        & &                &   &   &      & \\
        & main group        & 70  & 28.56 & 7.05 &        &        & &                &   &   &      & \\
        & metal complexes   & 50  & 17.64 & 9.24 &        &        & &                &   &   &      & \\
        & reactivity        & 70  & 11.91 & 2.59 &        &        & &                &   &   &      & \\
        & relaxations       & 30  & 1.27 & 0.17 &        &        & &                &   &   &      & \\
\addlinespace
OPoly26~\citep{levine2026openpolymers2026opoly26} & charged           & 70  & 0.037 & 0.07 & 0.0015 & 0.0290 & $\omega$B97M-V & $\omega$B97M-V & 2 & 4 & 0.01 & pre-training \\
        & charged 2         & 70  & 0.011 & 0.02 &        &        & &                &   &   &      & \\
        & fragmented        & 60  & 5.02 & 8.14 &        &        & &                &   &   &      & \\
        & reactivity        & 80  & 0.660 & 1.07 &        &        & &                &   &   &      & \\
        & unfragmented      & 70  & 0.180 & 0.55 &        &        & &                &   &   &      & \\
\midrule
OMat24~\citep{barrosoluque2024openmaterials2024omat24} & AIMD              & 20  & 54.21 & 3.66 & 0.2505 & 0.6669 & PBE & PBE            & 0.5 & 5 & 0.01 & pre-training \\
        & rattled           & 60  & 33.22 & 3.63 &        &        & &                &   &   &      & \\
\addlinespace
sAlex25~\citep{cavignac2026ai} & main              & 20  & 14.40 & 0.46 & 0.0780 & 0.4167 & PBE & PBE            & 0.5 & 5 & 0.01 & pre-training \\
        & extra             & 20  & 1.94 & 0.07 &        &        & &                &   &   &      & \\
\addlinespace
OC22~\citep{tran2023open} &                   & 5   & 5.58 & 0.32 & 0.0282 & 0.2096 & PBE & PBE            & 0.5 & 5 & 0.01 & pre-training \\
ODAC25~\citep{Sriram_2026} &                   & 3   & 30.58 & 2.54 & 0.0040 & 0.0313 & PBE+D3(BJ)$^\dagger$ & PBE            & 0.5 & 5 & 0.01 & pre-training \\
OMC25~\citep{gharakhanyan2025openmolecularcrystals2025} &                   & 10  & 24.87 & 4.68 & 0.0014 & 0.0285 & PBE+D3(0)$^\dagger$ & PBE            & 0.5 & 5 & 0.01 & pre-training \\
\midrule
OC20~\citep{Chanussot2021} & in-domain         & 2   & 133.93 & 2.85 & 0.0317 & 0.2005 & RPBE & RPBE           & 1 & 2 & 0.01 & pre-training \\
        & MD                & 2   & 38.32 & 0.79 &        &        & &                &   &   &      & \\
        & multi-adsorbate   & 10  & 21.80 & 3.51 &        &        & &                &   &   &      & \\
        & rattled           & 2   & 16.68 & 0.35 &        &        & &                &   &   &      & \\
        & slabs             & 5   & 13.17 & 0.75 &        &        & &                &   &   &      & \\
\addlinespace
OC25~\citep{sahoo2026oc25} &                   & 100 & 7.40 & 15.51 & 0.0180 & 0.1715 & RPBE+D3(0)$^\dagger$ & RPBE           & 1 & 2 & 0.01 & pre-training \\
\midrule
OMat24 (+U)  &       & --- & --- & --- & 0.2505 & 0.6669 & PBE+U & PBE+U          & 0.5 & 5 & 0.01 & head only \\
sAlex25 (+U) &              & --- & --- & --- &        &        & &                &   &   &      & \\
\addlinespace
OMol25 (no disp.) &         & --- & --- & --- & 0.1430 & 0.2626 & $\omega$B97M-D4$^\dagger$ & dispersion-free & 2 & 4 & 0.01 & head only \\
\addlinespace
MatPES~\citep{kaplan2025foundationalpotentialenergysurface} &                   & --- & --- & --- & 0.1436 & 0.7854 & r2SCAN & r2SCAN (MatPES) & 4 & 4 & 1    & LoRA, rank 16 \\
MAD~\citep{mazitov2025massiveatomicdiversitycompact} &                   & --- & --- & --- & 0.9418 & 1.5541 & r2SCAN & r2SCAN (MAD)    & 4 & 4 & 0.01 & LoRA, rank 16 \\
\bottomrule
\end{tabular}%
}
\caption{\textbf{Multi-task setup of \dataname.} Each dataset defines its own dataset embedding, elemental reference energies, and energy normalizer ($\mu_d$, $\sigma_d$) shared across its subsets, with PBE+U reusing the OMat24 statistics. Datasets using the same density functional share an output head and supervised loss weights ($\lambda_E$, $\lambda_F$, $\lambda_S$). We list each subset's integer sampling weight $w$ (repetitions per pass over the mixture), structure count $N$ (in millions), and pre-filtering share of pre-training atoms (\Cref{sec:dataset_map}). The three heads above the bottom rule are trained jointly during pre-training; the remaining four are added via post-hoc fine-tuning with either a frozen backbone (PBE+U, dispersion-free) or LoRA adapters (r2SCAN). $^\dagger$Analytical dispersion (D3 or D4) is subtracted from energy, force, and stress labels prior to training so these datasets can share the base functional's head; the dispersion-free head is trained on OMol25 structures relabeled at $\omega$B97M-D4 and paired with an explicit dispersion correction at inference.}
\label{tab:dataset_map}
\end{table*}

Before the first attention block, each atom $i$ is mapped to an initial hidden vector $\vh^{(0)}_i \in \R^{d}$ combining its atomic number $Z_i$, local neighborhood geometry $\vg_i$, dataset embedding $D_t$, and global charge--spin vector $\vc$. Denoting RMSNorm with learned scale by $\mathrm{N}(\cdot)$ and the SiLU activation by $\sigma$,
\begin{equation}
\label{eqn:embedding}
    \vh^{(0)}_i = \mathrm{N}\!\left(\sigma\!\left(W_n\left[\mathrm{N}(E_{Z_i});\, \mathrm{N}(\vg_i)\right]\right)\right) + D_{t} + \vc,
\end{equation}
where $E \in \R^{110 \times d}$ is a learned element lookup table and $W_n \in \R^{d \times 2d}$ projects the concatenated element and geometry vectors. Just as in the Transformer backbone, \emph{no edge features are stored}: pairwise displacements are contracted directly into per-atom summaries.

\paragraph*{Geometric embedding.} We summarize the local environment around atom $i$ via distance-resolved zeroth and first moments of its neighbor density. Given displacements $\vr_{ijL} = \vx_j + L - \vx_i$ over neighbors $j$ and periodic lattice images $L$, with $d_{ijL} = \|\vr_{ijL}\|_2$, we compute
\begin{align}
    n_{im} &= \sum_{j, L} \varepsilon \!\left(\frac{d_{ijL}}{r_c}\right) \phi_m(d_{ijL}), \\
    \vm_{im} &= \sum_{j, L} \varepsilon \!\left(\frac{d_{ijL}}{r_c}\right) \phi_m(d_{ijL})\, \vr_{ijL} \;\in \R^3,
\end{align}
where $\phi_m$ is a radial basis with fixed centers $\mu_m$ evenly spaced on $[0, 0.8\, r_{\max}]$ and fixed width equal to the grid spacing, and $\varepsilon(x) = (1 - x^{\alpha})^{\beta}$ is the polynomial cutoff envelope of \Cref{eqn:bias} with learnable cutoff $r_c \le r_{\max}$ and exponents $\alpha, \beta$. Stacking $n_{im}$ into $\vn_i \in \R^M$ and $\vm_{im}$ into $\mathbf{M}_i \in \R^{M \times 3}$, learned linear projections $W_s, W_v \in \R^{512 \times M}$ contract along the basis dimension:
\begin{equation}
    \vs_i = W_s \log\!\left(1 + \vn_i\right), \qquad V_i = W_v\, \mathbf{M}_i \in \R^{512 \times 3}.
\end{equation}
We compute two such moment groups ($M = 128$ basis functions each) with independent learnable envelopes capped at $r_{\max} = 6$\,\AA{} and $30$\,\AA, masking out the $30$\,\AA{} group on periodic systems just as in the attention blocks (\Cref{sec:attn_details}). Concatenating both groups and passing through a two-layer MLP yields
\begin{equation}
    \vg_i = \sigma\!\left(W_2\, \sigma\!\left(W_1 \left[\vs^{0}_i;\, \mathrm{vec}\,V^{0}_i;\, \vs^{1}_i;\, \mathrm{vec}\,V^{1}_i\right] + \vb_1\right)\right).
\end{equation}

\paragraph*{Dataset identity, charge, and spin.} Because \dataname combines multiple DFT codes, functionals, and numerical settings, each sample adds a learned dataset vector $D_t \in \R^d$ shared across subsets generated with identical DFT settings (\Cref{tab:dataset_map}). Total system charge $Q$ and spin multiplicity $S$ are broadcast to all atoms via
\begin{equation}
    \vc = \mathrm{N}\!\left(\sigma\!\left(W_c\left[\mathrm{N}(\vw_q Q + \vb_q);\, \mathrm{N}(\vw_s S + \vb_s)\right]\right)\right),
\end{equation}
with $\vw_q, \vb_q, \vw_s, \vb_s \in \R^{d}$ and $W_c \in \R^{d \times 2d}$. Datasets that omit spin labels (bulk materials and surfaces) receive a dedicated placeholder spin value so the model can distinguish unspecified spin from a closed-shell singlet.

\subsection{Attention Block}
\label{sec:attn_details}

\paragraph*{Block layout.} Each Transformer block applies pre- and post-normalized attention and SwiGLU \citep{shazeer2020glu} feedforward sublayers around residual connections using RMSNorm \citep{zhang2019root}:
\begin{align}
    \vh' &= \vh + \mathrm{N}\big(\mathrm{Attn}(\mathrm{N}(\vh))\big), \\
    \vh'' &= \vh' + \mathrm{N}\big(\mathrm{MLP}(\mathrm{N}(\vh'))\big),
\end{align}
with MLP hidden dimension $4d$ and a final RMSNorm after the last block. Attention projections omit bias terms, and no dropout is used.

\paragraph*{Head groups.} All attention heads have dimension $128$, with per-head RMSNorm applied to queries and keys prior to their dot product. Every layer divides its heads equally into short-range and long-range groups ($12+12$ in Teacher, $8+8$ in Large, and $4+4$ in Medium and Small), each governed by one learnable envelope $(r_c, \alpha, \beta)$ per layer. Cutoffs are initialized at $5$\,\AA{} and bounded above by $6$\,\AA{} (short-range) and $30$\,\AA{} (long-range; \Cref{fig:cutoffs}). Long-range heads attend over all atom pairs in molecules (OMol25 and OPoly26) and are masked out for periodic systems.

\begin{table*}[t]
\centering
\small
\setlength{\tabcolsep}{4pt}
\resizebox{\textwidth}{!}{%
\begin{tabular}{@{}lllrlrlrrrr@{}}
\toprule
 & & & & Peak learning rate, & Batch & GPU & & GPU- & H100-eq. & \\
Model & Stage & Forces & Steps & schedule & [atoms] & type & GPUs & hours & GPU-hours & FLOPs \\
\midrule
Teacher & Direct pre-training & direct & 2M & 5e-4, 10k warmup, cosine to 1e-5 & 640k & B300 & 32 & $7{,}000$ & $15{,}900$ & $1.2\times10^{22}$ \\
        & Conservative fine-tuning & gradient & 1M & 1e-4, 1k warmup, cosine to 1e-6 & 640k & B300 & 32 & $8{,}000$ & $18{,}200$ & $1.2\times10^{22}$ \\
\addlinespace
Large   & Direct, distilled & direct & 2M & 7e-4, 10k warmup, cosine to 1e-5 & 640k & GB300 & 16 & $3{,}200$ & $8{,}100$ & $2.9\times10^{21}$ \\
        & Conservative, distilled & gradient & 1M & 1e-4, 1k warmup, cosine to 1e-6 & 640k & B300 & 32 & $4{,}700$ & $10{,}700$ & $2.9\times10^{21}$ \\
\addlinespace
Medium  & Direct, distilled & direct & 2M & 1e-3, 10k warmup, cosine to 1e-5 & 640k & GB200 & 16 & $3{,}500$ & $8{,}800$ & $1.1\times10^{21}$ \\
        & Conservative, distilled & gradient & 1M & 1e-4, 1k warmup, cosine to 1e-6 & 640k & GB300 & 16 & $3{,}100$ & $7{,}800$ & $1.1\times10^{21}$ \\
\addlinespace
Small   & Direct, distilled & direct & 2M & 1e-3, 10k warmup, cosine to 1e-5 & 640k & GB200 & 16 & (joint) & (joint) & $5.3\times10^{20}$ \\
        & Conservative, distilled & gradient & 1M & 1e-4, 1k warmup, cosine to 1e-6 & 640k & GB300 & 16 & (joint) & (joint) & $5.3\times10^{20}$ \\
\midrule
UMA-S-1.1 & Direct pre-training & direct & 1.68M & 8e-4, cosine & 88k & H200 & 128 & $15{,}400$ & $15{,}400$ & $\approx 2\times10^{20}$ \\
        & Conservative fine-tuning & gradient & 1M & 4e-4, cosine & 88k & H200 & 256 & $30{,}700$ & $30{,}700$ & $\approx 5\times10^{20}$ \\
\addlinespace
UMA-M-1.1 & Direct pre-training & direct & 2.08M & 8e-4, cosine & 44k & H200 & 128 & $43{,}000$ & $43{,}000$ & $1.2\times10^{21}$ \\
        & Conservative fine-tuning & gradient & 545k & 4e-4, cosine & 44k & H200 & 256 & $86{,}000$ & $86{,}000$ & $\approx 2\times10^{21}$ \\
\addlinespace
UMA-L & Direct pre-training & direct & 2.58M & 8e-4, cosine & 44k & H100 & 128 & $76{,}800$ & $76{,}800$ & $\approx 2\times10^{22}$ \\
        & Stress fine-tuning & direct & 350k (both) & 4e-4, cosine & 44k & H100 & 128 & $12{,}300$ & $12{,}300$ & --- \\
        & FP32 fine-tuning & direct &  & 4e-4, cosine & 44k & H100 & 128 & $6{,}100$ & $6{,}100$ & --- \\
\addlinespace
UMA-S-1.2 & Conservative, stage 1 & gradient & 2 epochs & 8e-4, cosine & 88k & --- & --- & $\approx 35{,}000$ & $\approx 35{,}000$ & $\approx 6\times10^{20}$ \\
        & Conservative, stage 2 & gradient & 1 epoch & 4e-4, cosine & 88k & --- & --- & $\approx 17{,}500$ & $\approx 17{,}500$ & $\approx 3\times10^{20}$ \\
\bottomrule
\end{tabular}%
}
\caption{\textbf{Training stages and compute cost.} ``Direct'' stages predict forces and stresses from output heads; ``gradient'' stages differentiate total energy. Medium and Small are distilled in one joint run, whose GPU-hours are listed under Medium. FLOPs for \modelname are $6ND$ (direct) and $12ND$ (gradient), with $N$ active parameters and $D$ atoms processed, excluding the Teacher forward pass during distillation. H100-equivalent GPU-hours scale GPU-hours by each GPU's peak dense bf16 throughput relative to an H100 (H200: $1.0$; B300: $2.27$; GB200 and GB300: $2.53$). UMA settings and GPU-hours are from \citet{wood2026umafamilyuniversalmodels}; values marked $\approx$ are our estimates.}
\label{tab:train_stages}
\end{table*}

\paragraph*{Smooth cutoff and radial--angular gate.} In \Cref{eqn:bias}, we set $m = -23$. To guarantee smooth forces at $r_c$, both the content score $q_i \cdot k_j$ and the radial--angular gate $C_{ijL}$ are multiplied by a smooth taper $t(r)$ that decays from $1$ to $0$ over $[r_c - 0.5\,\text{\AA}, r_c]$, and both quantities are smoothly clamped to $[-10, 10]$. Only short-range heads include $C_{ijL}$, which expands pair displacements in four Gaussians evenly spaced on $[0, 6]$\,\AA{} crossed with real solid harmonics up to degree $\ell = 3$ ($4 \times 16 = 64$ basis functions per head). We initialize $W_u = 0$ so the gate is inactive at the start of training.

\paragraph*{Directional values.} Because a weighted sum of value vectors carries no explicit directional geometry, each short-range head augments its output with an attention-weighted geometric moment
\begin{equation}
    \vd_i = \sum_j a_{ij}\, \vp(\vr_{ij}),
\end{equation}
where $a_{ij}$ are the head's attention weights and $\vp(\vr)$ stacks the $19$ Cartesian monomials of degree $1$ through $3$ in $\vr_{ij}$ (averaged over periodic images using the weights of \Cref{eqn:bias}). We add a zero-initialized linear projection of $\vd_i$ to the head output, passing directional neighbor information to each atom without storing edge features.

\subsection{Output Heads}
\label{sec:head_details}

Each density functional uses a dedicated output head (\Cref{tab:dataset_map}) consisting of a SwiGLU layer of hidden width $2d$ followed by a linear projection to the per-atom scalar $\epsilon_i$ in \Cref{eqn:energy}, with atomic energies accumulated in fp64. Conservative models obtain forces and stresses by differentiating total energy with respect to atomic positions and cell strain, whereas direct pre-training heads predict $\epsilon_i$ alongside three force and six stress components per atom.

\section{Training Details}
\label{sec:details_training}

\subsection{Datasets, Heads, and Sampling}
\label{sec:dataset_map}

\Cref{tab:dataset_map} details how each dataset in \dataname maps to an output head, dataset embedding, elemental energy reference, energy normalizer, and mixture weight (\Cref{sec:multitask}).

\paragraph*{Corpus size and mixture weights.} Across all pre-training splits, \dataname totals $543$ million structures and $37$ billion atoms. Each subset is repeated $w$ times per pass over the mixture, making its atom share proportional to $w$ times its atom count. Although the $\omega$B97M-V, PBE, and RPBE corpora represent $20\%$, $31\%$, and $49\%$ of unique atoms, our difficulty-informed weights allocate $61\%$, $15\%$, and $24\%$ of sampled pre-training atoms to the three heads, respectively.

\paragraph*{Filtering and augmentation.} During training, we discard structures exceeding $350$ atoms as well as frames whose maximum atomic force exceeds $50$\,eV/\AA{} in OMat24 or $20$\,eV/\AA{} in OMC25 and ODAC25; no filtering is applied at validation or inference. Each training structure undergoes a uniformly random $\mathrm{SO}(3)$ rotation applied consistently to positions, lattice vectors, forces, and stresses, with no other data augmentation. Datasets that omit charge and spin metadata default to neutral charge and singlet multiplicity.

\subsection{Training Stages and Hyperparameters}
\label{sec:train_stages}

We train the Teacher in two stages (\Cref{tab:train_stages}), initializing the second stage from the exponential moving average (EMA) weights of the first.

\paragraph*{Direct pre-training.} We first train from scratch for $2$M steps using direct energy, force, and stress heads, avoiding second-order backpropagation through the network so that most pre-training FLOPs go toward representation learning. Each step packs structures of at most $350$ atoms into $1{,}856$ fixed-length sequences (${\sim}640{,}000$ atoms per batch) across $32$ GPUs. Layerwise cutoffs $r_c$ and envelope exponents $\alpha, \beta$ are optimized jointly with a dedicated learning rate during this stage.

\paragraph*{Conservative fine-tuning.} We then switch to energy-only heads, computing forces and stresses via backpropagation (\Cref{sec:head_details}), freezing all cutoff envelopes, removing $\operatorname{arcsinh}$ compression on forces and stresses (\Cref{sec:loss_details}), and adding the solvent-free OC25 subset to the mixture of \Cref{tab:dataset_map} for $1$M steps. Energy heads, normalizers, and loss weights carry over unchanged.

Both stages use Adam with weight decay $0.01$ on weight matrices, global gradient-norm clipping at $1.0$, and weight EMA with decay $0.999$ (used for all released checkpoints). Update steps with anomalous loss or gradient spikes are skipped.

\subsection{Loss and Normalization}
\label{sec:loss_details}

Production training uses the supervised loss $\mathcal{L}_{\text{sup}}$ (\Cref{eqn:loss}) with the per-head weights $(\lambda_E, \lambda_F, \lambda_S)$ in \Cref{tab:dataset_map} held fixed across stages.

\paragraph*{Energy, forces, and stress.} Per-atom energy outputs $\epsilon_i$ are clamped to $[-6, 6]$ before evaluating \Cref{eqn:energy} in fp64. To prevent hydrogen-rich molecules from receiving disproportionately small per-atom errors, we weight each structure's compressed energy error $\tilde{E}_s$ (\Cref{sec:multitask}) by the ratio of total atoms $N_s$ to non-hydrogen heavy atoms $N^{\text{heavy}}_s$:
\begin{equation}
    \mathcal{L}_E = \frac{1}{|\mathcal{B}|} \sum_{s \in \mathcal{B}} \frac{N_s}{\max(N^{\text{heavy}}_s, 1)}\, \big| \tilde{E}_s - \tilde{E}^{\text{DFT}}_s \big| .
\end{equation}
Force errors use the per-atom Euclidean norm averaged over all unfixed atoms in the batch (\Cref{eqn:loss_f}), while stress errors take the Euclidean norm across the six independent Voigt components averaged over structures carrying stress labels. Direct pre-training applies $\operatorname{arcsinh}$ compression to forces (with per-dataset scale $\sigma^F_d$) and stresses (with per-dataset mean and scale), whereas conservative fine-tuning penalizes uncompressed errors directly in physical units.

\paragraph*{Reference energies and normalizers.} For each dataset $d$, elemental reference energies $e^{\text{ref}}_d(z)$ are obtained by linear least squares of total energy against composition (after subtracting D3 dispersion on OMC25, ODAC25, and OC25; \Cref{tab:dataset_map}). From the residual per-atom energies, we set $\mu_d$ to the mean and $\sigma_d$ to $1.4826$ times the median absolute deviation for robustness against heavy tails; $\sigma^F_d$ is defined analogously from force components. Structures with forces above $50$\,eV/\AA{} are excluded when computing these statistics.

\subsection{Distillation}
\label{sec:distill_details}

Student distillation follows the same two stages as the Teacher (\Cref{tab:train_stages}), adding the feature-matching term of \Cref{eqn:distill} with weight $\lambda = 10$ in both phases. A randomly initialized student first trains with direct heads against ground-truth labels and the final post-RMSNorm atomic embeddings of the frozen direct Teacher; it is then converted to conservative gradient-based forces and fine-tuned against the conservative Teacher's final embeddings. No intermediate representations or Teacher energy/force predictions are matched, and the bias-free linear adapter $W$ mapping student width to Teacher width is discarded after training. Aside from model dimensions and peak learning rates (\Cref{tab:train_stages}), students inherit all Teacher hyperparameters. Medium and Small share a single training job and Teacher forward pass per batch.

\subsection{Additional Heads}
\label{sec:extra_heads}

Beyond the three pre-trained heads ($\omega$B97M-V, PBE, and RPBE), each released conservative model includes four post-hoc heads (\Cref{tab:dataset_map}) trained without modifying the base weights.

\paragraph*{r2SCAN (MatPES and MAD).} Both heads attach rank-$16$ LoRA adapters \citep{hu2021loralowrankadaptationlarge} to backbone attention and MLP projections alongside a new output head initialized from PBE, active only when that head is selected. We train on MatPES r2SCAN for $5$k steps ($2.5$k--$4$k for students) and on MAD-1.6 for $100$k steps.

\paragraph*{PBE+U.} We train this head with a frozen backbone on Hubbard-corrected subsets of OMat24 and sAlex25. At inference, structures containing a $U$-corrected transition metal together with $\mathrm{O}$ or $\mathrm{F}$ route to PBE+U, and all other PBE materials route to PBE.

\paragraph*{Dispersion-free $\omega$B97M.} We train this head with a frozen backbone on OMol25 structures relabeled with $\omega$B97M-D4 after stripping D4 ($100$k steps for the Teacher), so it can be paired with an external dispersion correction at inference.

\subsection{Scaling-Law and Difficulty Experiments}
\label{sec:empirical_details}

\paragraph*{Compute scaling laws.} Following the IsoFLOP methodology of \citet{hoffmann2022trainingcomputeoptimallargelanguage}, we sweep parameter counts from $72$M to $3.3$B (varying width and depth at fixed head count) across compute budgets $C = 6ND \in [3\times 10^{19},\, 3\times 10^{21}]$\,FLOPs, where $N$ is parameter count and $D$ is total atoms processed (\Cref{fig:scaling}). Every run uses a cosine schedule matched to its step horizon and the pre-training data mixture and loss, with batch sizes and peak learning rates tuned per budget on one pilot size. We evaluate the geometric mean of energy and force MAEs across five validation splits (two from OMat24, plus sAlex25, OMol25, and OC25), normalizing each metric by its median across runs so energies and forces carry equal weight; restricting to molecular or periodic splits yields the domain-specific curves in \Cref{fig:scaling}. Parabolic fits in $\log N$ locate each budget's minimum, and extrapolating the resulting power law to our $\mathcal{O}(10^{22})$-FLOP budget gives an optimal size near $1.6$B parameters ($1.5$B molecular, $2.3$B periodic), from which we set our $1.62$B Teacher.

\paragraph*{Dataset difficulty.} To estimate relative learning difficulty (\Cref{fig:data_difficulty}), we train an earlier model variant with a separate head per subset for $100$k steps on an atom-balanced mixture. Fitting power laws to each subset's training energy and force errors versus step count, we extrapolate the steps required to reach half the error of the best UMA baseline. These steps-to-target estimates guided the compute split across levels of theory, while within-functional subset weights (\Cref{tab:dataset_map}) were adjusted manually to discount high trajectory redundancy.

\clearpage
\begin{widetext}
{\fontsize{5.5}{6.5}\selectfont\setlength{\tabcolsep}{1.1pt}
\topcaption{\textbf{Full list of molecular benchmark errors.} Mean absolute error (MAE) and signed-error standard deviation (in parentheses), in kcal/mol, across each benchmark ($n$ data points; best MAE per row in bold, second best underlined). T, L, M, and S denote the \modelname Teacher, Large, Medium, and Small models; UMA-S is UMA-S-1.2.1, MACE-P is MACE-POLAR-L, eSEN is eSEN-md-d, AScAIP is AllScAIP, and PET and SO3LR are the large OMol25-trained variants.\label{tab:ccsd_benchmarks}}
\tablefirsthead{\toprule Dataset & $n$ & Citation & \modelname{} T & \modelname{} L & \modelname{} M & \modelname{} S & UMA-S & UMA-M & MACE-P & eSEN & AScAIP & PET & SO3LR \\ \midrule}
\tablehead{\multicolumn{14}{l}{\textit{Table~\thetable{} (continued)}} \\ \toprule Dataset & $n$ & Citation & \modelname{} T & \modelname{} L & \modelname{} M & \modelname{} S & UMA-S & UMA-M & MACE-P & eSEN & AScAIP & PET & SO3LR \\ \midrule}
\tabletail{\bottomrule}
\tablelasttail{\bottomrule}
\begin{xtabular}{l r l rrrrrrrrrrr}
\multicolumn{14}{l}{\textbf{Barrier heights (GSCDB138)}} \\
BH28 & 28 & \parbox[t]{1.35cm}{\raggedright \cite{Liang2025,Karton_2019}} & \textbf{0.97(1.25)} & 1.12(1.42) & 1.21(1.53) & 1.06(1.25) & 1.11(1.36) & 1.26(1.74) & 1.11(1.29) & 1.04(1.33) & 1.01(1.33) & \underline{0.99(1.28)} & 7.89(6.07) \\
BH46 & 46 & \parbox[t]{1.35cm}{\raggedright \cite{Liang2025,Zhao2008BH76,zhao2005multi,zhao2005benchmark}} & 1.54(1.54) & 1.51(1.34) & 1.48(1.24) & 1.71(1.37) & 1.55(1.53) & 1.74(2.34) & 1.99(2.94) & \textbf{1.39(1.88)} & \underline{1.47(1.95)} & 4.69(11.1) & 9.26(13.6) \\
BH876 & 876 & \parbox[t]{1.35cm}{\raggedright \cite{Liang2025,Prasad2021}} & \textbf{1.56(2.09)} & 1.67(2.21) & 2.02(2.77) & 2.32(2.98) & 1.72(2.38) & \underline{1.63(2.21)} & 1.99(2.48) & 1.69(2.40) & 1.69(2.33) & 1.70(2.71) & 7.22(8.28) \\
BHDIV7 & 7 & \parbox[t]{1.35cm}{\raggedright \cite{Liang2025,Goerigk2017}} & 1.42(1.21) & \underline{1.42(1.14)} & 1.55(1.23) & \textbf{1.39(1.41)} & 1.59(1.41) & 1.67(1.06) & 2.06(2.22) & 1.44(1.12) & 1.44(1.22) & 1.54(1.11) & 3.32(4.64) \\
BHPERI11 & 11 & \parbox[t]{1.35cm}{\raggedright \cite{Liang2025,goerigk2010general}} & 1.42(1.16) & 1.64(1.23) & 1.51(1.73) & 1.86(2.26) & \textbf{1.09(0.74)} & 1.22(1.06) & 2.16(1.67) & \underline{1.14(0.77)} & 1.80(1.20) & 1.69(1.39) & 14.3(2.86) \\
BHROT27 & 27 & \parbox[t]{1.35cm}{\raggedright \cite{Liang2025,Goerigk2017}} & \underline{0.25(0.30)} & 0.25(0.30) & 0.27(0.33) & 0.27(0.33) & 0.25(0.31) & 0.25(0.30) & 0.29(0.36) & 0.25(0.30) & 0.27(0.34) & \textbf{0.23(0.29)} & 0.45(0.62) \\
CRBH14 & 14 & \parbox[t]{1.35cm}{\raggedright \cite{Liang2025,Yu2015CRBH}} & 1.04(0.64) & 1.13(0.77) & 1.28(1.15) & \textbf{0.72(0.76)} & 0.97(0.73) & 1.13(0.62) & \underline{0.76(0.66)} & 0.99(0.61) & 1.01(0.80) & 1.27(0.52) & 2.42(3.21) \\
DBH22 & 22 & \parbox[t]{1.35cm}{\raggedright \cite{Liang2025,Karton2008DBH,Zheng_2007}} & \textbf{1.02(1.11)} & 1.27(1.43) & 1.17(1.43) & 1.96(3.15) & 1.33(1.56) & \underline{1.15(1.60)} & 2.80(3.48) & 1.16(1.54) & 1.74(2.50) & 4.59(11.0) & 7.74(10.4) \\
INV23 & 23 & \parbox[t]{1.35cm}{\raggedright \cite{Liang2025,Goerigk_2016}} & \textbf{1.11(1.32)} & 1.28(1.56) & 1.35(1.58) & 1.38(1.67) & 1.44(2.13) & 1.35(2.24) & 2.37(6.03) & 1.38(2.12) & \underline{1.18(1.52)} & 1.35(1.87) & 2.98(4.12) \\
ORBH35 & 35 & \parbox[t]{1.35cm}{\raggedright \cite{Liang2025,Chan2018}} & 3.14(5.52) & \underline{2.56(4.44)} & 3.22(5.35) & 2.82(4.45) & 2.94(4.99) & 2.62(4.54) & 3.62(5.42) & \textbf{2.54(4.24)} & 3.15(5.04) & 3.92(6.43) & 4.73(5.91) \\
PX9 & 9 & \parbox[t]{1.35cm}{\raggedright \cite{Liang2025,Karton2012PX}} & 2.16(1.10) & 2.72(2.53) & 2.45(0.94) & \underline{1.91(2.19)} & 2.64(0.81) & 3.20(1.43) & \textbf{1.70(1.30)} & 2.26(0.77) & 2.90(1.14) & 2.14(1.57) & 5.53(7.58) \\
WCPT26 & 26 & \parbox[t]{1.35cm}{\raggedright \cite{Liang2025,Karton2012WCPT}} & 1.90(1.38) & 1.93(1.42) & \textbf{1.67(1.51)} & 1.80(1.61) & 1.83(1.36) & 1.93(1.39) & \underline{1.80(1.55)} & 1.83(1.33) & 1.94(1.37) & 1.96(1.55) & 3.75(3.15) \\
\midrule
\multicolumn{14}{l}{\textbf{Isomerisation (GSCDB138)}} \\
AlkIsomer11 & 11 & \parbox[t]{1.35cm}{\raggedright \cite{Liang2025,Karton_2009}} & 0.11(0.06) & 0.10(0.05) & 0.11(0.05) & 0.12(0.05) & 0.10(0.05) & 0.10(0.05) & \textbf{0.07(0.03)} & 0.11(0.06) & 0.12(0.06) & \underline{0.08(0.04)} & 0.54(0.45) \\
C20C246 & 6 & \parbox[t]{1.35cm}{\raggedright \cite{Liang2025,Manna_2016}} & 25.0(27.7) & 29.4(34.8) & 27.2(31.2) & 29.2(30.9) & 16.0(15.4) & 34.5(42.1) & \textbf{13.3(14.7)} & \underline{16.0(19.4)} & 38.6(43.8) & 16.8(19.7) & 42.9(25.5) \\
C60ISO7 & 7 & \parbox[t]{1.35cm}{\raggedright \cite{Liang2025,Sure_2017}} & 8.98(7.67) & 8.70(7.78) & \underline{5.37(6.29)} & \textbf{3.73(4.42)} & 11.1(6.28) & 17.4(8.94) & 14.6(10.2) & 25.8(19.6) & 8.16(3.57) & 12.0(6.67) & 53.3(20.3) \\
DIE60 & 60 & \parbox[t]{1.35cm}{\raggedright \cite{Liang2025,Yu_2014}} & 0.58(0.64) & 0.56(0.63) & \underline{0.56(0.63)} & 0.59(0.61) & 0.59(0.65) & 0.58(0.64) & 0.70(0.75) & 0.57(0.65) & \textbf{0.56(0.65)} & 0.62(0.69) & 1.29(1.49) \\
EIE22 & 22 & \parbox[t]{1.35cm}{\raggedright \cite{Liang2025,Yu_2015An}} & 0.20(0.24) & 0.21(0.26) & 0.21(0.25) & 0.22(0.27) & \textbf{0.19(0.23)} & 0.21(0.25) & 0.22(0.24) & 0.21(0.25) & \underline{0.19(0.23)} & 0.19(0.24) & 0.96(0.83) \\
ISO34 & 34 & \parbox[t]{1.35cm}{\raggedright \cite{Liang2025,grimme2007compute}} & 0.67(0.79) & 0.68(0.79) & 0.67(0.79) & 0.68(0.80) & 0.68(0.80) & 0.68(0.79) & \underline{0.67(0.80)} & \textbf{0.67(0.77)} & 0.68(0.80) & 0.67(0.78) & 1.40(1.79) \\
ISOL23 & 23 & \parbox[t]{1.35cm}{\raggedright \cite{Liang2025,huenerbein2010effects}} & 1.63(2.35) & 1.59(2.28) & 1.64(2.40) & \underline{1.58(2.40)} & 1.65(2.35) & 1.59(2.33) & \textbf{1.35(1.88)} & 1.66(2.35) & 1.63(2.43) & 1.62(2.36) & 3.17(3.98) \\
ISOMERIZATION20 & 20 & \parbox[t]{1.35cm}{\raggedright \cite{Liang2025,karton2011w4}} & 1.35(1.68) & 1.38(1.70) & \underline{1.33(1.66)} & 1.42(1.74) & 1.47(1.75) & 1.46(1.79) & 1.42(1.77) & 1.52(1.87) & 1.37(1.69) & \textbf{1.29(1.63)} & 2.49(3.77) \\
PArel & 20 & \parbox[t]{1.35cm}{\raggedright \cite{Liang2025,Goerigk2017}} & 0.59(0.87) & 0.57(0.81) & 0.58(0.78) & 1.06(1.52) & \underline{0.55(0.77)} & 0.57(0.83) & \textbf{0.45(0.80)} & 0.63(0.90) & 0.70(0.96) & 0.62(0.83) & 1.25(1.78) \\
Styrene42 & 42 & \parbox[t]{1.35cm}{\raggedright \cite{Liang2025,Karton_2012Explicitly}} & 1.38(1.69) & 1.41(1.73) & 1.47(1.82) & \underline{1.36(1.64)} & 1.41(1.82) & 1.41(1.78) & 1.49(1.88) & 1.46(1.85) & \textbf{1.35(1.73)} & 1.48(1.84) & 4.89(6.59) \\
TAUT15 & 15 & \parbox[t]{1.35cm}{\raggedright \cite{Liang2025,Goerigk2017}} & 0.34(0.46) & \textbf{0.33(0.46)} & 0.33(0.46) & 0.38(0.50) & 0.34(0.46) & 0.34(0.47) & 0.40(0.51) & 0.36(0.48) & 0.34(0.46) & \underline{0.33(0.46)} & 0.77(0.96) \\
\midrule
\multicolumn{14}{l}{\textbf{Intramolecular NCI (GSCDB138)}} \\
ACONF & 15 & \parbox[t]{1.35cm}{\raggedright \cite{Liang2025,Gruzman_2009}} & 0.10(0.06) & 0.09(0.06) & 0.10(0.06) & \underline{0.09(0.06)} & 0.10(0.06) & 0.10(0.06) & 0.11(0.07) & 0.10(0.06) & \textbf{0.09(0.06)} & 0.11(0.06) & 0.20(0.06) \\
Amino20x4 & 80 & \parbox[t]{1.35cm}{\raggedright \cite{Liang2025,Kesharwani_2016}} & 0.21(0.26) & 0.21(0.26) & 0.23(0.29) & \textbf{0.20(0.25)} & 0.22(0.27) & 0.21(0.26) & 0.21(0.27) & \underline{0.21(0.25)} & 0.23(0.28) & 0.21(0.26) & 0.32(0.42) \\
BUT14DIOL & 64 & \parbox[t]{1.35cm}{\raggedright \cite{Liang2025,kozuch2014conformational}} & \textbf{0.04(0.05)} & 0.04(0.06) & 0.04(0.05) & 0.04(0.05) & \underline{0.04(0.05)} & 0.04(0.05) & 0.06(0.05) & 0.04(0.06) & 0.05(0.06) & 0.05(0.05) & 0.12(0.15) \\
ICONF & 17 & \parbox[t]{1.35cm}{\raggedright \cite{Liang2025,Goerigk2017}} & 0.25(0.37) & 0.25(0.36) & 0.34(0.46) & 0.40(0.56) & 0.26(0.34) & \textbf{0.19(0.27)} & 0.37(0.46) & \underline{0.24(0.36)} & 0.28(0.41) & 0.24(0.40) & 0.76(1.36) \\
IDISP & 6 & \parbox[t]{1.35cm}{\raggedright \cite{Liang2025,goerigk2010general}} & \underline{1.87(3.02)} & 1.90(2.99) & 1.90(3.08) & 1.96(3.16) & 1.98(3.18) & 1.91(3.04) & 2.14(3.36) & 1.97(3.15) & 1.91(3.11) & 1.92(2.97) & \textbf{1.45(0.52)} \\
MCONF & 51 & \parbox[t]{1.35cm}{\raggedright \cite{Liang2025,fogueri2013melatonin}} & 0.42(0.30) & 0.43(0.31) & 0.43(0.31) & \textbf{0.39(0.27)} & 0.43(0.31) & 0.44(0.31) & \underline{0.41(0.28)} & 0.43(0.31) & 0.43(0.31) & 0.46(0.31) & 0.60(0.40) \\
PCONF21 & 18 & \parbox[t]{1.35cm}{\raggedright \cite{Liang2025,vreha2005structure,goerigk2013accurate}} & 0.67(0.77) & 0.66(0.77) & 0.65(0.77) & 0.61(0.72) & 0.69(0.77) & 0.69(0.78) & \underline{0.57(0.65)} & 0.67(0.75) & 0.66(0.78) & 0.66(0.75) & \textbf{0.50(0.56)} \\
Pentane13 & 13 & \parbox[t]{1.35cm}{\raggedright \cite{Liang2025,Martin_2013}} & 0.11(0.06) & \underline{0.10(0.06)} & 0.11(0.07) & 0.10(0.07) & 0.11(0.07) & 0.11(0.06) & 0.13(0.09) & 0.11(0.06) & \textbf{0.07(0.05)} & 0.11(0.06) & 0.25(0.18) \\
SCONF & 17 & \parbox[t]{1.35cm}{\raggedright \cite{Liang2025,csonka2009evaluation}} & \textbf{0.15(0.23)} & 0.18(0.28) & 0.42(0.24) & 0.42(0.25) & 0.27(0.36) & 0.20(0.28) & 0.30(0.37) & 0.23(0.31) & 0.26(0.31) & \underline{0.16(0.24)} & 1.19(1.06) \\
UPU23 & 23 & \parbox[t]{1.35cm}{\raggedright \cite{Liang2025,Kruse_2015}} & \underline{0.45(0.60)} & 0.45(0.57) & 0.52(0.57) & 0.45(0.57) & 0.49(0.64) & 0.45(0.61) & 0.49(0.58) & 0.54(0.65) & 0.64(0.66) & \textbf{0.37(0.52)} & 0.64(0.89) \\
\midrule
\multicolumn{14}{l}{\textbf{Noncovalent (GSCDB138)}} \\
3B-69 & 69 & \parbox[t]{1.35cm}{\raggedright \cite{Liang2025,Rezac2015Benchmark}} & \textbf{0.12(0.11)} & 0.15(0.15) & 0.17(0.20) & 0.21(0.26) & 0.20(0.25) & 0.19(0.23) & \underline{0.13(0.10)} & 0.20(0.24) & 0.14(0.18) & 0.14(0.14) & 0.22(0.31) \\
3BHET & 20 & \parbox[t]{1.35cm}{\raggedright \cite{Liang2025,Ochieng_2023}} & \underline{0.14(0.10)} & \textbf{0.14(0.13)} & 0.17(0.17) & 0.17(0.14) & 0.18(0.16) & 0.15(0.13) & 0.18(0.15) & 0.18(0.13) & 0.17(0.18) & 0.68(1.66) & 0.44(0.58) \\
A19Rel6 & 114 & \parbox[t]{1.35cm}{\raggedright \cite{Liang2025,Witte_2015}} & \textbf{0.05(0.06)} & \underline{0.05(0.07)} & 0.07(0.10) & 0.07(0.09) & 0.06(0.08) & 3.13(14.7) & 0.07(0.09) & 0.51(2.00) & 0.11(0.30) & 0.05(0.08) & 0.40(0.67) \\
A24 & 24 & \parbox[t]{1.35cm}{\raggedright \cite{Liang2025,Rezac2013Describing}} & \underline{0.06(0.08)} & \textbf{0.06(0.07)} & 0.07(0.09) & 0.07(0.08) & 0.07(0.08) & 0.33(0.91) & 0.10(0.13) & 0.13(0.31) & 0.19(0.42) & 0.10(0.19) & 0.67(0.97) \\
ADIM6 & 6 & \parbox[t]{1.35cm}{\raggedright \cite{Liang2025,grimme2010consistent}} & 0.15(0.18) & 0.18(0.19) & 0.17(0.19) & 0.17(0.19) & 0.19(0.20) & 0.21(0.20) & \textbf{0.11(0.11)} & 0.17(0.19) & 0.17(0.20) & \underline{0.15(0.19)} & 0.22(0.27) \\
AHB21 & 21 & \parbox[t]{1.35cm}{\raggedright \cite{Liang2025,Lao_2015}} & 0.37(0.47) & 0.38(0.48) & 0.42(0.56) & 0.43(0.51) & 0.42(0.55) & \underline{0.34(0.42)} & \textbf{0.31(0.35)} & 0.41(0.51) & 0.50(0.80) & 8.17(16.5) & 5.49(7.07) \\
Bauza30 & 30 & \parbox[t]{1.35cm}{\raggedright \cite{Liang2025,Bauza_2013}} & \textbf{0.56(0.70)} & \underline{0.57(0.64)} & 0.88(0.80) & 0.79(1.06) & 1.05(1.00) & 0.72(0.84) & 0.80(0.99) & 0.81(0.95) & 1.82(1.48) & 2.25(2.22) & 5.07(4.33) \\
BzDC215 & 215 & \parbox[t]{1.35cm}{\raggedright \cite{Liang2025,Crittenden_2009}} & \underline{0.20(0.17)} & 0.22(0.18) & 0.26(0.21) & 0.21(0.21) & 0.23(0.21) & 2.42(11.6) & 1.73(4.47) & 1.58(6.57) & 0.37(0.35) & \textbf{0.16(0.17)} & 0.48(0.71) \\
CARBHB8 & 8 & \parbox[t]{1.35cm}{\raggedright \cite{Liang2025,Goerigk2017}} & 0.18(0.26) & 0.20(0.31) & 0.14(0.19) & 0.25(0.30) & \textbf{0.14(0.18)} & \underline{0.14(0.21)} & 0.33(0.35) & 0.18(0.20) & 0.17(0.14) & 0.16(0.25) & 1.20(1.27) \\
CHB6 & 6 & \parbox[t]{1.35cm}{\raggedright \cite{Liang2025,Lao_2015}} & 0.69(0.82) & 0.68(0.74) & 0.68(0.82) & \underline{0.57(0.66)} & 0.59(0.64) & 0.60(0.74) & 0.71(0.66) & 0.58(0.68) & 0.61(0.67) & \textbf{0.46(0.62)} & 11.2(15.2) \\
CT20 & 20 & \parbox[t]{1.35cm}{\raggedright \cite{Liang2025,Steinmann_2012}} & \textbf{0.10(0.10)} & 0.20(0.17) & 0.28(0.14) & 0.43(0.22) & 0.17(0.16) & 0.12(0.12) & 0.28(0.34) & \underline{0.11(0.14)} & 0.30(0.25) & 0.22(0.20) & 2.47(1.63) \\
DS14 & 14 & \parbox[t]{1.35cm}{\raggedright \cite{Liang2025,Mintz2012}} & 0.07(0.08) & \underline{0.07(0.08)} & 0.08(0.09) & 0.09(0.09) & 0.08(0.09) & \textbf{0.07(0.08)} & 0.14(0.09) & 0.07(0.08) & 0.07(0.08) & 0.09(0.10) & 0.41(0.47) \\
FmH2O10 & 10 & \parbox[t]{1.35cm}{\raggedright \cite{Liang2025,lao2013improved}} & 1.85(0.15) & 1.78(0.12) & 1.80(0.14) & \textbf{1.49(0.17)} & \underline{1.52(0.14)} & 2.21(0.15) & 2.08(0.16) & 1.96(0.21) & 1.81(0.14) & 50.0(0.16) & 5.74(0.56) \\
H2O16Rel4 & 4 & \parbox[t]{1.35cm}{\raggedright \cite{Liang2025,yoo2010high}} & 0.13(0.10) & 0.17(0.13) & 0.23(0.15) & 0.22(0.06) & 0.16(0.12) & 0.21(0.13) & 0.25(0.19) & \textbf{0.06(0.08)} & 0.43(0.26) & 0.13(0.12) & \underline{0.12(0.07)} \\
H2O20Rel9 & 9 & \parbox[t]{1.35cm}{\raggedright \cite{Liang2025,kazimirski2003search}} & 0.19(0.24) & 0.25(0.24) & 0.23(0.33) & 0.24(0.22) & \textbf{0.17(0.24)} & 0.19(0.23) & 0.19(0.30) & \underline{0.18(0.21)} & 0.34(0.45) & 0.20(0.26) & 0.32(0.35) \\
HB49 & 49 & \parbox[t]{1.35cm}{\raggedright \cite{Liang2025,Boese_2015}} & \textbf{0.17(0.25)} & 0.18(0.27) & \underline{0.17(0.25)} & 0.25(0.39) & 0.24(0.39) & 0.70(2.69) & 0.20(0.28) & 0.53(1.87) & 0.25(0.55) & 0.39(1.55) & 1.66(2.47) \\
HB262 & 262 & \parbox[t]{1.35cm}{\raggedright \cite{Liang2025,Rezac2020}} & 0.12(0.16) & 0.13(0.17) & 0.13(0.17) & 0.14(0.17) & 0.12(0.16) & \textbf{0.12(0.16)} & 0.18(0.17) & \underline{0.12(0.16)} & 0.13(0.16) & 0.13(0.17) & 0.56(0.46) \\
HCP32 & 32 & \parbox[t]{1.35cm}{\raggedright \cite{Liang2025,Oliveira_2017}} & 0.54(0.65) & 0.53(0.69) & 0.68(0.86) & 0.63(0.83) & \underline{0.44(0.53)} & \textbf{0.42(0.48)} & 0.72(0.86) & 0.60(0.76) & 0.72(0.91) & 0.63(0.73) & 3.73(2.83) \\
He3 & 49 & \parbox[t]{1.35cm}{\raggedright \cite{Liang2025,lang2023three}} & \underline{9.97(24.1)} & 26.3(67.2) & 31.6(64.0) & 30.0(65.5) & \textbf{9.93(17.3)} & 96.7(107) & 14.2(23.3) & 66.2(30.4) & 196(25.7) & 13.0(23.9) & 10.7(27.1) \\
HEAVY28 & 28 & \parbox[t]{1.35cm}{\raggedright \cite{Liang2025,grimme2010consistent}} & \textbf{0.29(0.41)} & 0.38(0.46) & \underline{0.36(0.46)} & 0.63(0.85) & 0.65(0.89) & 1.12(1.60) & 0.59(0.62) & 0.39(0.53) & 1.03(1.44) & 0.58(0.88) & 0.76(0.88) \\
HSG & 21 & \parbox[t]{1.35cm}{\raggedright \cite{Liang2025,faver2011formal}} & \underline{0.09(0.11)} & \textbf{0.09(0.11)} & 0.10(0.13) & 0.10(0.12) & 0.09(0.11) & 0.11(0.11) & 0.12(0.13) & 0.11(0.12) & 0.10(0.12) & 0.13(0.15) & 0.58(0.78) \\
HW30 & 30 & \parbox[t]{1.35cm}{\raggedright \cite{Liang2025,Copeland_2012}} & 0.15(0.19) & 0.15(0.18) & 0.15(0.20) & 0.16(0.21) & \underline{0.14(0.19)} & \textbf{0.14(0.18)} & 0.16(0.19) & 0.16(0.20) & 0.16(0.22) & 0.15(0.19) & 0.45(0.34) \\
HW6Cl5 & 5 & \parbox[t]{1.35cm}{\raggedright \cite{Liang2025,lao2013improved}} & 0.62(0.38) & 0.66(0.36) & 0.69(0.35) & \textbf{0.50(0.32)} & 0.58(0.41) & 0.72(0.41) & \underline{0.52(0.33)} & 0.68(0.34) & 0.54(0.40) & 6.12(0.34) & 5.75(2.15) \\
HW6F & 6 & \parbox[t]{1.35cm}{\raggedright \cite{Liang2025,lao2013improved}} & 0.31(0.38) & 0.30(0.33) & 0.38(0.46) & \underline{0.29(0.31)} & 0.39(0.42) & 0.40(0.43) & 0.52(0.28) & 0.40(0.45) & \textbf{0.19(0.22)} & 48.7(0.39) & 13.5(1.55) \\
IHB100 & 100 & \parbox[t]{1.35cm}{\raggedright \cite{Liang2025,Rezac2020}} & \textbf{0.27(0.34)} & \underline{0.28(0.36)} & 0.37(0.96) & 0.43(0.89) & 0.34(0.54) & 3.23(6.08) & 0.36(0.45) & 2.06(3.61) & 0.92(1.41) & 0.35(0.45) & 2.63(3.81) \\
IHB100x2 & 200 & \parbox[t]{1.35cm}{\raggedright \cite{Liang2025,Rezac2020}} & \underline{0.35(0.45)} & \textbf{0.34(0.45)} & 0.42(0.98) & 0.47(0.92) & 0.41(0.64) & 3.19(5.97) & 0.44(0.56) & 2.08(3.56) & 0.91(1.37) & 0.42(0.54) & 3.00(4.37) \\
IL16 & 16 & \parbox[t]{1.35cm}{\raggedright \cite{Liang2025,Lao_2015}} & 0.85(0.48) & \underline{0.83(0.48)} & 0.94(0.47) & 0.93(0.60) & \textbf{0.82(0.55)} & 0.91(0.47) & 0.97(0.58) & 0.87(0.55) & 0.83(0.56) & 1.88(2.27) & 2.63(2.07) \\
NBC10 & 184 & \parbox[t]{1.35cm}{\raggedright \cite{Liang2025,takatani2007performance,hohenstein2009effects}} & 0.13(0.16) & 0.13(0.15) & 0.15(0.17) & 0.16(0.22) & 0.14(0.17) & 0.14(0.18) & 0.16(0.21) & \textbf{0.12(0.17)} & 0.14(0.15) & \underline{0.13(0.18)} & 0.50(0.88) \\
NC11 & 11 & \parbox[t]{1.35cm}{\raggedright \cite{Liang2025,Smith_2014}} & \underline{0.20(0.28)} & \textbf{0.19(0.35)} & 0.36(0.55) & 0.37(0.56) & 0.24(0.44) & 2.01(3.08) & 1.15(3.13) & 1.08(1.74) & 1.77(2.40) & 0.36(0.78) & 1.17(1.17) \\
O24 & 24 & \parbox[t]{1.35cm}{\raggedright \cite{Liang2025,madajczyk2021dataset}} & 5.43(21.3) & 4.83(21.0) & 4.88(17.9) & \textbf{2.15(5.84)} & 26.4(92.7) & 20.3(59.5) & \underline{3.37(6.56)} & 16.9(64.6) & 6.49(17.9) & 6.43(21.8) & 9.12(13.1) \\
O24x4 & 96 & \parbox[t]{1.35cm}{\raggedright \cite{Liang2025,madajczyk2021dataset}} & 7.35(36.6) & \underline{5.07(20.3)} & 6.81(33.7) & 6.08(32.1) & 28.3(90.0) & 19.8(50.4) & \textbf{3.13(6.31)} & 19.9(67.5) & 8.80(24.6) & 7.56(25.3) & 8.74(13.8) \\
PNICO23 & 23 & \parbox[t]{1.35cm}{\raggedright \cite{Liang2025,setiawan2015strength}} & 0.32(0.42) & 0.38(0.44) & 0.60(0.73) & 0.56(0.49) & 0.29(0.38) & 0.28(0.37) & 0.73(0.71) & \textbf{0.26(0.29)} & \underline{0.28(0.36)} & 0.31(0.46) & 2.16(1.98) \\
RG10N & 275 & \parbox[t]{1.35cm}{\raggedright \cite{Liang2025,przybytek2017pair}} & 3.60(20.0) & 3.29(18.8) & 3.22(18.3) & 3.35(18.3) & \textbf{0.15(0.41)} & 153(349) & 600(9e3) & 24.0(32.5) & 42.1(35.7) & \underline{0.67(4.04)} & 1.24(11.9) \\
RG18 & 18 & \parbox[t]{1.35cm}{\raggedright \cite{Liang2025,Goerigk2017}} & \textbf{0.08(0.11)} & \underline{0.09(0.10)} & 0.13(0.14) & 0.14(0.23) & 0.11(0.15) & 73.7(171) & 14.7(26.7) & 12.8(15.1) & 20.9(28.7) & 0.12(0.13) & 1.49(2.70) \\
S22 & 22 & \parbox[t]{1.35cm}{\raggedright \cite{Liang2025,jurevcka2006benchmark}} & 0.25(0.33) & 0.24(0.31) & \underline{0.24(0.30)} & 0.25(0.35) & 0.24(0.30) & 0.25(0.33) & \textbf{0.23(0.32)} & 0.24(0.33) & 0.28(0.36) & 0.26(0.35) & 0.48(0.66) \\
S66 & 66 & \parbox[t]{1.35cm}{\raggedright \cite{Liang2025,Rezac2011_1}} & 0.16(0.18) & 0.16(0.18) & 0.15(0.18) & 0.17(0.22) & 0.16(0.18) & 0.18(0.19) & \textbf{0.12(0.15)} & 0.17(0.19) & 0.17(0.18) & \underline{0.15(0.18)} & 0.51(0.48) \\
S66Rel7 & 462 & \parbox[t]{1.35cm}{\raggedright \cite{Liang2025,Rezac2011_1}} & 0.10(0.14) & 0.10(0.14) & 0.10(0.14) & 0.11(0.17) & 0.10(0.15) & 0.10(0.16) & \textbf{0.09(0.13)} & 0.10(0.15) & 0.10(0.14) & \underline{0.09(0.12)} & 0.23(0.35) \\
Shields38 & 38 & \parbox[t]{1.35cm}{\raggedright \cite{Liang2025,Temelso_2011}} & 1.20(0.65) & 1.23(0.66) & 1.18(0.64) & 1.19(0.63) & 1.24(0.66) & 1.29(0.68) & \textbf{1.11(0.62)} & 1.18(0.64) & 1.24(0.67) & \underline{1.12(0.63)} & 4.02(1.95) \\
SW49Bind22 & 22 & \parbox[t]{1.35cm}{\raggedright \cite{Liang2025,Mardirossian_2013}} & 0.47(0.37) & 0.51(0.43) & 0.35(0.33) & 0.40(0.43) & 0.58(0.44) & 0.52(0.41) & 0.53(0.40) & \textbf{0.28(0.31)} & \underline{0.35(0.38)} & 0.42(0.41) & 2.21(0.99) \\
SW49Rel28 & 28 & \parbox[t]{1.35cm}{\raggedright \cite{Liang2025,Mardirossian_2013}} & 0.40(0.43) & 0.46(0.49) & \underline{0.35(0.39)} & 0.46(0.42) & 0.44(0.49) & 0.43(0.45) & 0.45(0.47) & \textbf{0.31(0.33)} & 0.44(0.46) & 0.40(0.41) & 0.85(0.97) \\
TA13 & 13 & \parbox[t]{1.35cm}{\raggedright \cite{Liang2025,Tentscher_2013}} & 1.71(2.60) & 1.69(2.15) & \underline{1.55(1.99)} & \textbf{1.44(1.79)} & 2.01(3.03) & 40.5(80.5) & 5.57(9.46) & 26.4(86.6) & 1.85(2.44) & 8.69(19.9) & 10.8(13.6) \\
WATER27 & 27 & \parbox[t]{1.35cm}{\raggedright \cite{Liang2025,manna2017water27,Bryantsev_2009}} & 1.63(1.40) & 1.64(1.39) & 1.59(1.34) & \underline{1.55(1.34)} & 1.67(1.42) & 1.76(1.52) & \textbf{1.55(1.37)} & 1.61(1.35) & 1.70(1.61) & 1.57(1.35) & 7.34(9.11) \\
X40 & 40 & \parbox[t]{1.35cm}{\raggedright \cite{Liang2025,Rezac2012}} & 0.14(0.18) & 0.14(0.19) & 0.15(0.20) & 0.22(0.30) & 0.17(0.23) & \underline{0.14(0.18)} & 0.22(0.19) & 0.14(0.19) & 0.21(0.26) & \textbf{0.12(0.15)} & 1.31(1.80) \\
X40x5 & 200 & \parbox[t]{1.35cm}{\raggedright \cite{Liang2025,Rezac2012}} & \underline{0.21(0.31)} & 0.23(0.32) & 0.25(0.35) & 0.30(0.43) & 0.25(0.36) & 0.21(0.30) & 0.34(0.38) & 0.22(0.32) & 0.26(0.37) & \textbf{0.21(0.31)} & 1.68(2.41) \\
XB25 & 25 & \parbox[t]{1.35cm}{\raggedright \cite{Liang2025,Kozuch_2013}} & 0.39(0.33) & 0.42(0.38) & 0.42(0.45) & 0.52(0.44) & 0.48(0.34) & \underline{0.35(0.31)} & 0.64(0.34) & \textbf{0.34(0.45)} & 0.52(0.56) & 0.49(0.53) & 3.43(3.16) \\
\midrule
\multicolumn{14}{l}{\textbf{Thermochemistry (GSCDB138)}} \\
AE18 & 18 & \parbox[t]{1.35cm}{\raggedright \cite{Liang2025,Chakravorty_1993}} & \underline{5.89(7.06)} & 5.89(7.06) & 5.89(7.06) & 5.89(7.06) & \textbf{5.88(7.05)} & 5.89(7.06) & 7.63(9.49) & 5.89(7.06) & 5.89(7.06) & 1e5(1e5) & 1e5(1e5) \\
AL2X6 & 6 & \parbox[t]{1.35cm}{\raggedright \cite{Liang2025,johnson2008delocalization}} & 1.92(0.99) & 2.19(0.74) & 1.98(1.43) & 2.53(1.67) & \textbf{1.52(1.34)} & 3.12(3.50) & 6.09(4.50) & 2.77(2.45) & 4.53(4.65) & \underline{1.89(1.55)} & 10.1(6.77) \\
ALK8 & 8 & \parbox[t]{1.35cm}{\raggedright \cite{Liang2025,Goerigk2017}} & 8.13(11.4) & 8.32(9.12) & 7.06(9.19) & \textbf{5.75(7.06)} & 16.0(23.3) & \underline{6.31(7.49)} & 43.8(68.6) & 24.9(35.1) & 12.8(16.7) & 26.9(38.5) & 26.5(12.7) \\
AlkAtom19 & 19 & \parbox[t]{1.35cm}{\raggedright \cite{Liang2025,Karton_2009}} & 1.86(0.41) & 1.85(0.41) & \underline{1.84(0.40)} & 1.85(0.41) & \textbf{1.46(0.29)} & 1.93(0.42) & 64.2(21.7) & 1.86(0.41) & 1.86(0.41) & 48.5(13.1) & 340(113) \\
ALKBDE10 & 10 & \parbox[t]{1.35cm}{\raggedright \cite{Liang2025,Yu_2015Components}} & 4.40(4.78) & 4.36(4.72) & 4.70(4.69) & 4.41(4.45) & \underline{4.28(3.81)} & 7.18(6.82) & 11.0(8.19) & 4.68(4.38) & \textbf{4.17(3.42)} & 9.87(9.36) & 43.3(52.4) \\
AlkIsod14 & 14 & \parbox[t]{1.35cm}{\raggedright \cite{Liang2025,Karton_2009}} & 0.99(0.41) & 0.99(0.41) & 1.01(0.41) & \textbf{0.92(0.38)} & 1.00(0.41) & 0.95(0.39) & 1.48(0.61) & \underline{0.93(0.38)} & 1.08(0.45) & 0.99(0.42) & 2.69(1.33) \\
BDE99MR & 16 & \parbox[t]{1.35cm}{\raggedright \cite{Liang2025,Chan2017}} & 4.61(4.04) & 4.15(4.03) & 5.16(4.38) & 7.13(5.76) & 4.49(4.05) & 4.47(3.85) & 9.75(8.30) & \underline{4.00(3.82)} & \textbf{2.71(3.15)} & 12.9(11.1) & 24.9(16.9) \\
BDE99nonMR & 83 & \parbox[t]{1.35cm}{\raggedright \cite{Liang2025,Chan2017}} & \underline{1.61(2.54)} & 2.19(3.44) & \textbf{1.61(2.57)} & 1.82(2.52) & 1.94(2.87) & 2.91(4.75) & 4.69(6.90) & 2.06(2.99) & 2.25(3.37) & 8.35(14.3) & 16.1(18.7) \\
BH76RC & 30 & \parbox[t]{1.35cm}{\raggedright \cite{Liang2025,zhao2005multi,zhao2005benchmark}} & 0.93(1.11) & 0.94(1.10) & \underline{0.92(1.08)} & 0.96(1.08) & 0.93(1.12) & 0.93(1.06) & 2.32(4.17) & 0.94(1.03) & \textbf{0.86(0.87)} & 7.49(13.5) & 13.8(18.7) \\
BSR36 & 36 & \parbox[t]{1.35cm}{\raggedright \cite{Liang2025,Chan2016BSR,steinmann2009unified}} & 0.57(0.23) & 0.58(0.25) & 0.61(0.25) & \underline{0.44(0.19)} & 0.58(0.23) & 0.48(0.18) & 1.72(0.83) & \textbf{0.44(0.19)} & 0.74(0.31) & 0.59(0.26) & 5.03(3.22) \\
CR20 & 20 & \parbox[t]{1.35cm}{\raggedright \cite{Liang2025,yu2016can}} & 0.44(0.50) & 0.43(0.50) & 0.44(0.49) & 0.46(0.49) & 0.43(0.50) & 0.45(0.49) & \underline{0.41(0.46)} & 0.44(0.50) & 0.42(0.50) & \textbf{0.40(0.47)} & 2.13(2.49) \\
DARC & 14 & \parbox[t]{1.35cm}{\raggedright \cite{Liang2025,johnson2008delocalization}} & 1.08(0.52) & 1.12(0.51) & 1.23(0.48) & 1.04(0.58) & 1.12(0.49) & 1.11(0.53) & \textbf{0.96(0.60)} & 1.07(0.52) & 1.19(0.49) & \underline{0.98(0.55)} & 4.12(4.90) \\
DC13 & 13 & \parbox[t]{1.35cm}{\raggedright \cite{Liang2025,Goerigk2017}} & 10.7(18.5) & 13.1(23.9) & 13.8(24.5) & 15.0(27.7) & 9.43(18.3) & 16.4(31.4) & 10.1(19.6) & \underline{9.08(13.1)} & 18.5(35.2) & \textbf{9.03(14.0)} & 41.3(94.6) \\
DIPCS9 & 9 & \parbox[t]{1.35cm}{\raggedright \cite{Liang2025,Goerigk2017}} & \underline{5.88(4.10)} & 6.10(5.54) & 6.44(6.78) & 35.7(42.0) & \textbf{5.68(5.61)} & 353(293) & 40.4(48.8) & 391(286) & 48.8(60.8) & 61.0(106) & 133(70.7) \\
EA50 & 50 & \parbox[t]{1.35cm}{\raggedright \cite{Liang2025,Ermis2021}} & 6.22(9.48) & \underline{5.86(7.31)} & 5.98(7.87) & 7.37(11.9) & \textbf{4.90(5.09)} & 13.1(53.6) & 11.1(20.7) & 7.69(13.2) & 6.02(13.3) & 8.93(13.0) & 15.2(25.0) \\
FH51 & 51 & \parbox[t]{1.35cm}{\raggedright \cite{Liang2025,Friedrich_2015,friedrich2013incremental}} & 1.15(1.66) & \underline{1.13(1.64)} & 1.14(1.64) & 1.18(1.69) & 1.16(1.67) & 1.16(1.67) & 1.14(1.66) & 1.15(1.66) & 1.19(1.71) & \textbf{1.12(1.65)} & 3.77(4.54) \\
G21EA & 25 & \parbox[t]{1.35cm}{\raggedright \cite{Liang2025,Parthiban2001}} & 6.37(11.5) & 5.81(7.72) & 5.60(8.62) & 4.75(5.15) & \underline{3.73(3.65)} & 5.31(8.66) & 7.36(8.92) & 5.51(8.23) & \textbf{3.11(3.56)} & 10.5(14.7) & 15.9(23.1) \\
G21IP & 36 & \parbox[t]{1.35cm}{\raggedright \cite{Liang2025,Parthiban2001}} & 50.7(103) & 46.9(102) & 41.6(100) & 37.8(92.4) & \textbf{3.29(3.70)} & 95.4(108) & 20.8(40.4) & 100(132) & \underline{5.64(8.19)} & 85.1(134) & 71.0(74.4) \\
G2RC24 & 24 & \parbox[t]{1.35cm}{\raggedright \cite{Liang2025,curtiss1991gaussian}} & 2.74(4.27) & 2.46(3.48) & 2.47(3.56) & 2.43(3.39) & 2.15(3.00) & 2.20(3.01) & 2.45(3.46) & \textbf{2.07(2.95)} & \underline{2.12(2.96)} & 2.23(3.06) & 8.99(11.3) \\
HAT707MR & 202 & \parbox[t]{1.35cm}{\raggedright \cite{Liang2025,Karton2017HAT}} & 3.93(4.81) & 3.55(4.72) & 4.65(5.44) & 7.07(8.53) & 3.64(4.61) & 4.04(5.24) & 5.58(6.65) & \underline{3.48(4.67)} & \textbf{2.64(3.30)} & 11.2(18.2) & 20.5(25.6) \\
HAT707nonMR & 505 & \parbox[t]{1.35cm}{\raggedright \cite{Liang2025,Karton2017HAT}} & \underline{2.01(2.78)} & 2.93(4.29) & 2.02(2.84) & 2.06(2.78) & \textbf{2.01(2.82)} & 3.11(4.69) & 6.45(7.59) & 2.22(2.96) & 3.00(3.75) & 16.8(26.1) & 24.9(31.9) \\
HEAVYSB11 & 11 & \parbox[t]{1.35cm}{\raggedright \cite{Liang2025,Goerigk2017}} & 2.87(2.74) & 3.79(3.27) & 3.68(3.77) & 4.40(5.16) & 2.67(2.27) & 4.52(4.28) & 4.50(5.57) & \underline{2.66(2.97)} & 3.77(2.85) & \textbf{2.58(1.47)} & 16.0(16.3) \\
HNBrBDE18 & 18 & \parbox[t]{1.35cm}{\raggedright \cite{Liang2025,Chan2018}} & 2.52(0.74) & 2.51(0.75) & \textbf{2.42(0.80)} & 2.59(0.78) & 2.48(0.92) & 21.0(41.0) & 4.12(1.30) & 2.70(0.85) & \underline{2.48(0.78)} & 2.52(0.87) & 22.1(1.97) \\
IP23 & 23 & \parbox[t]{1.35cm}{\raggedright \cite{Liang2025,Cheng2007}} & 38.2(112) & 37.6(112) & 37.4(112) & 39.4(111) & \textbf{4.03(6.19)} & 101(100) & 32.7(72.6) & 185(136) & \underline{7.26(11.1)} & 41.2(123) & 62.9(80.9) \\
IP30 & 30 & \parbox[t]{1.35cm}{\raggedright \cite{Liang2025,Luo2012}} & 6.97(6.27) & 6.42(5.48) & 6.17(4.99) & \underline{6.06(4.68)} & \textbf{5.80(4.85)} & 102(108) & 6.84(6.45) & 173(130) & 10.4(14.3) & 6.23(5.62) & 24.5(15.8) \\
MB08-165 & 165 & \parbox[t]{1.35cm}{\raggedright \cite{Liang2025,korth2009mindless}} & \textbf{4.01(5.03)} & \underline{4.18(5.01)} & 5.13(6.08) & 5.07(6.08) & 5.24(6.27) & 4.24(5.38) & 5.35(6.87) & 4.82(6.00) & 4.63(5.93) & 4.49(5.46) & 20.0(23.9) \\
MB16-43 & 43 & \parbox[t]{1.35cm}{\raggedright \cite{Liang2025,Goerigk2017}} & 15.9(13.6) & 17.9(14.0) & 24.4(20.0) & 25.1(23.3) & 23.4(19.5) & \textbf{12.4(13.7)} & 27.9(25.0) & 22.4(19.5) & \underline{14.5(16.9)} & 19.7(17.1) & 70.8(52.8) \\
MX34 & 34 & \parbox[t]{1.35cm}{\raggedright \cite{Liang2025,Chan_2023}} & 19.0(18.0) & 16.6(14.8) & 16.9(16.1) & 17.9(17.8) & 14.9(13.5) & 16.4(14.5) & 49.9(53.3) & \textbf{12.6(13.6)} & \underline{14.0(12.9)} & 32.1(37.4) & 224(289) \\
NBPRC & 12 & \parbox[t]{1.35cm}{\raggedright \cite{Liang2025,goerigk2010general,goerigk2011efficient}} & 1.45(1.75) & 1.35(1.64) & \underline{1.05(1.33)} & 1.41(1.68) & \textbf{0.94(1.09)} & 1.27(1.55) & 2.82(3.30) & 1.16(1.39) & 1.79(2.09) & 1.88(2.51) & 3.34(3.52) \\
P34AE & 44 & \parbox[t]{1.35cm}{\raggedright \cite{Liang2025,Chan_2021}} & 4.92(3.82) & \underline{4.52(3.44)} & 4.87(3.44) & 4.96(3.55) & \textbf{4.33(3.11)} & 8.43(21.6) & 16.0(20.5) & 5.52(6.65) & 6.09(5.69) & 19.9(32.3) & 83.3(107) \\
P34EA & 9 & \parbox[t]{1.35cm}{\raggedright \cite{Liang2025,Chan_2021}} & 12.9(14.5) & 11.1(8.03) & 8.14(9.33) & 16.3(20.5) & 5.86(4.35) & \textbf{2.65(1.12)} & 31.4(33.7) & \underline{2.65(1.12)} & 2.65(1.12) & 18.2(22.9) & 19.0(20.5) \\
P34IP & 15 & \parbox[t]{1.35cm}{\raggedright \cite{Liang2025,Chan_2021}} & 111(117) & 103(117) & 104(112) & 73.9(112) & \textbf{3.38(2.28)} & 33.6(28.5) & 33.7(54.5) & 78.0(103) & \underline{4.33(3.78)} & 163(138) & 50.6(39.1) \\
PA26 & 26 & \parbox[t]{1.35cm}{\raggedright \cite{Liang2025,Goerigk2017}} & \underline{2.08(2.13)} & 2.41(3.19) & 3.09(7.19) & 14.8(65.7) & \textbf{1.85(1.86)} & 6.51(21.2) & 2.11(2.46) & 18.5(41.9) & 2.35(3.87) & 302(22.7) & 309(5.67) \\
PlatonicRE18 & 18 & \parbox[t]{1.35cm}{\raggedright \cite{Liang2025,Karton_2016Heats}} & 2.93(3.46) & 3.08(3.64) & 2.96(3.52) & 2.57(3.30) & 2.80(3.42) & \underline{2.42(2.68)} & 2.99(4.22) & 2.46(2.84) & 2.72(3.10) & \textbf{2.42(2.62)} & 21.0(22.8) \\
PlatonicTAE6 & 6 & \parbox[t]{1.35cm}{\raggedright \cite{Liang2025,Karton_2016Heats}} & \underline{3.94(2.00)} & \textbf{3.90(2.18)} & 3.95(2.10) & 4.34(0.99) & 4.83(0.98) & 4.95(1.12) & 95.4(52.3) & 4.97(1.06) & 4.43(1.21) & 6.96(5.38) & 505(236) \\
RC21 & 21 & \parbox[t]{1.35cm}{\raggedright \cite{Liang2025,grimme2013towards}} & 1.97(1.72) & 2.01(1.77) & \textbf{1.88(1.69)} & 29.2(66.4) & \underline{1.89(1.72)} & 3.41(6.87) & 2.66(2.73) & 10.2(28.3) & 3.12(5.93) & 19.9(32.9) & 10.4(6.37) \\
RSE43 & 43 & \parbox[t]{1.35cm}{\raggedright \cite{Liang2025,Zhao2012RSE,neese2009assessment}} & 0.78(0.54) & 0.84(0.54) & 0.76(0.56) & 0.83(0.55) & 0.88(0.57) & 1.10(1.10) & 0.63(0.80) & \underline{0.49(0.58)} & \textbf{0.42(0.50)} & 0.98(0.54) & 1.68(1.07) \\
SIE4x4 & 16 & \parbox[t]{1.35cm}{\raggedright \cite{Liang2025}} & 134(214) & 189(280) & 160(246) & 205(291) & \textbf{13.1(7.89)} & 121(117) & 37.6(52.8) & 103(140) & \underline{19.6(18.6)} & 226(251) & 79.5(69.1) \\
SN13 & 13 & \parbox[t]{1.35cm}{\raggedright \cite{Liang2025}} & 0.57(0.60) & 0.63(0.67) & 0.59(0.63) & 0.72(0.90) & 0.64(0.69) & 0.64(0.76) & 2.06(1.18) & \textbf{0.52(0.75)} & \underline{0.52(0.73)} & 2.35(2.97) & 40.0(5.45) \\
TAE\_W4-17MR & 17 & \parbox[t]{1.35cm}{\raggedright \cite{Liang2025}} & \underline{5.07(7.49)} & \textbf{4.89(7.56)} & 6.34(8.50) & 6.59(7.88) & 6.51(7.84) & 6.20(8.38) & 27.0(15.6) & 6.06(9.51) & 5.53(8.18) & 36.0(27.3) & 85.9(87.8) \\
TAE\_W4-17nonMR & 183 & \parbox[t]{1.35cm}{\raggedright \cite{Liang2025}} & \underline{1.73(2.40)} & 1.76(2.50) & 1.75(2.49) & 1.81(2.54) & \textbf{1.72(2.40)} & 1.96(3.04) & 22.3(15.8) & 1.73(2.39) & 1.93(2.78) & 30.7(41.6) & 73.2(97.4) \\
WCPT6 & 6 & \parbox[t]{1.35cm}{\raggedright \cite{Liang2025}} & 0.45(0.50) & 0.44(0.50) & 0.46(0.52) & 0.45(0.52) & 0.44(0.50) & 0.45(0.51) & \underline{0.44(0.50)} & 0.45(0.51) & \textbf{0.43(0.49)} & 0.47(0.53) & 0.88(0.99) \\
YBDE18 & 18 & \parbox[t]{1.35cm}{\raggedright \cite{Liang2025}} & 2.96(2.64) & 1.97(1.82) & \underline{1.93(1.75)} & \textbf{1.88(1.80)} & 3.75(3.94) & 3.85(2.92) & 3.92(3.73) & 2.94(2.19) & 3.22(2.00) & 1.94(1.85) & 7.10(7.94) \\
\midrule
\multicolumn{14}{l}{\textbf{Transition metals (GSCDB138)}} \\
3d4dIPSS & 32 & \parbox[t]{1.35cm}{\raggedright \cite{Liang2025,balabanov2006basis}} & 24.3(34.6) & 27.2(38.2) & 30.5(40.5) & 27.8(37.5) & \textbf{5.23(9.13)} & 47.5(37.0) & \underline{19.2(22.7)} & 47.5(37.0) & 47.5(37.0) & 54.7(40.7) & 62.4(58.2) \\
CUAGAU83 & 83 & \parbox[t]{1.35cm}{\raggedright \cite{Liang2025,Chan_2019}} & \textbf{8.60(11.6)} & \underline{11.3(15.0)} & 15.1(18.7) & 20.6(26.2) & 11.8(15.8) & 58.1(157) & 17.4(23.7) & 21.4(27.9) & 34.0(49.2) & 17.2(27.4) & 33.9(47.7) \\
DAPD & 12 & \parbox[t]{1.35cm}{\raggedright \cite{Liang2025,chan2023dapd}} & 11.2(7.74) & 9.93(5.44) & 9.47(6.04) & 11.4(7.31) & \textbf{4.62(3.17)} & 46.6(51.7) & \underline{8.33(7.33)} & 14.2(14.6) & 28.0(19.6) & 21.8(20.2) & 26.5(31.8) \\
MME52 & 52 & \parbox[t]{1.35cm}{\raggedright \cite{Liang2025,Wappett2023,Rezac2011_1}} & 3.34(5.35) & 3.14(5.06) & 3.16(5.73) & 3.50(6.40) & 3.09(5.53) & \textbf{2.87(4.85)} & 3.55(6.65) & \underline{2.93(5.00)} & 3.30(5.50) & 3.36(5.37) & 7.55(10.1) \\
MOBH28 & 56 & \parbox[t]{1.35cm}{\raggedright \cite{Liang2025,iron2019evaluating}} & \textbf{2.01(2.38)} & \underline{2.19(2.72)} & 2.79(3.45) & 3.16(3.99) & 2.26(2.95) & 2.24(2.99) & 2.76(3.62) & 2.45(3.29) & 2.82(3.82) & 2.40(3.18) & 9.10(12.0) \\
ROST61 & 61 & \parbox[t]{1.35cm}{\raggedright \cite{Liang2025,Maurer_2021}} & \textbf{2.85(3.83)} & \underline{2.93(3.95)} & 3.08(4.13) & 3.54(4.83) & 3.06(4.06) & 3.82(7.36) & 3.67(4.79) & 3.91(6.87) & 3.15(4.23) & 4.03(5.62) & 9.38(11.5) \\
TMD10 & 10 & \parbox[t]{1.35cm}{\raggedright \cite{Liang2025,chan2019assessment}} & 9.22(10.1) & 9.47(10.6) & 8.49(8.93) & 9.65(10.6) & \textbf{6.73(7.65)} & 12.3(10.2) & 9.02(12.3) & \underline{8.16(10.5)} & 8.86(9.80) & 18.9(22.4) & 33.5(34.8) \\
MOR13 & 13 & \parbox[t]{1.35cm}{\raggedright \cite{Liang2025,chan2019assessment}} & \textbf{1.82(2.21)} & \underline{1.98(2.17)} & 2.69(3.02) & 3.30(3.32) & 2.86(2.90) & 3.01(3.83) & 6.50(6.93) & 3.79(4.07) & 4.37(4.61) & 2.54(2.81) & 10.0(10.0) \\
TMB11 & 11 & \parbox[t]{1.35cm}{\raggedright \cite{Liang2025,chan2019assessment}} & \underline{1.74(2.26)} & 1.76(1.81) & 2.70(2.88) & 3.45(3.14) & 2.51(3.23) & \textbf{1.39(1.87)} & 3.50(3.14) & 1.79(2.40) & 2.77(3.30) & 2.09(2.36) & 6.20(6.50) \\
\midrule
\multicolumn{14}{l}{\textbf{Other benchmarks}} \\
37CONF8 & 259 & \parbox[t]{1.35cm}{\raggedright \cite{sharapa2019robust}} & 0.41(0.54) & 0.41(0.53) & 0.44(0.59) & 0.46(0.57) & 0.41(0.56) & 0.41(0.56) & 0.46(0.55) & \underline{0.41(0.55)} & 0.41(0.57) & \textbf{0.40(0.53)} & 1.07(1.33) \\
ACONFL & 50 & \parbox[t]{1.35cm}{\raggedright \cite{ehlert2022conformational,werner2023accurate}} & 0.41(0.44) & 0.45(0.46) & 0.43(0.45) & 0.42(0.46) & 0.44(0.46) & 0.45(0.47) & \textbf{0.32(0.36)} & 0.44(0.46) & \underline{0.36(0.40)} & 0.48(0.50) & 0.82(0.75) \\
DipConfS & 612 & \parbox[t]{1.35cm}{\raggedright \cite{plett2024toward}} & 0.33(0.42) & 0.33(0.42) & 0.33(0.42) & 0.34(0.43) & \textbf{0.31(0.40)} & 0.34(0.43) & \underline{0.32(0.40)} & 0.34(0.43) & 0.35(0.44) & 0.32(0.41) & 0.49(0.65) \\
Maltose222 & 222 & \parbox[t]{1.35cm}{\raggedright \cite{marianski2016assessing}} & 0.43(0.50) & 0.50(0.53) & 0.50(0.56) & 0.64(0.63) & 0.44(0.51) & 0.41(0.48) & 0.44(0.53) & \underline{0.41(0.50)} & 0.54(0.50) & \textbf{0.40(0.49)} & 0.86(1.04) \\
MPCONF196 & 196 & \parbox[t]{1.35cm}{\raggedright \cite{rezac2018mpconf196,plett2023mpconf196water}} & \underline{0.44(0.61)} & 0.45(0.62) & 0.46(0.63) & 0.46(0.64) & 0.45(0.63) & 0.44(0.62) & 0.44(0.60) & 0.44(0.62) & 0.47(0.65) & \textbf{0.42(0.58)} & 0.79(1.08) \\
UPU46 & 45 & \parbox[t]{1.35cm}{\raggedright \cite{kruse2015quantum}} & 0.46(0.55) & 0.46(0.53) & 0.54(0.55) & \underline{0.40(0.52)} & 0.47(0.58) & 0.44(0.55) & 0.47(0.55) & 0.55(0.61) & 0.67(0.63) & \textbf{0.36(0.49)} & 0.73(0.94) \\
Wiggle150 & 150 & \parbox[t]{1.35cm}{\raggedright \cite{brew2025wiggle150}} & 0.93(1.06) & 0.92(1.06) & \underline{0.90(1.08)} & 0.94(1.15) & 0.92(1.05) & 0.93(1.06) & \textbf{0.88(1.09)} & 0.94(1.11) & 0.91(1.12) & 0.91(1.06) & 1.48(2.06) \\
Glucose205 & 204 & \parbox[t]{1.35cm}{\raggedright \cite{marianski2016assessing}} & 0.62(0.38) & 0.60(0.40) & 0.65(0.41) & \textbf{0.53(0.50)} & 0.65(0.41) & 0.62(0.38) & 0.71(0.45) & 0.63(0.39) & 0.65(0.38) & \underline{0.55(0.37)} & 1.12(1.17) \\
SolvMPCONF196 & 196 & \parbox[t]{1.35cm}{\raggedright \cite{plett2023mpconf196water}} & 1.01(1.37) & 1.01(1.38) & 1.00(1.37) & 1.01(1.39) & 1.01(1.39) & 1.02(1.38) & \textbf{0.99(1.34)} & 1.00(1.36) & 1.02(1.38) & \underline{0.99(1.33)} & 1.39(1.80) \\
TorsionNet500 & 12000 & \parbox[t]{1.35cm}{\raggedright \cite{Rai2022}} & \textbf{0.10(0.15)} & 0.11(0.16) & 0.11(0.16) & 0.12(0.17) & 0.11(0.16) & \underline{0.10(0.15)} & 0.11(0.16) & 0.11(0.15) & 0.11(0.16) & 0.11(0.16) & 0.28(0.39) \\
X23 & 23 & \parbox[t]{1.35cm}{\raggedright \cite{Dolgonos2019}} & 1.32(1.10) & \underline{0.92(0.96)} & 0.99(1.00) & 1.54(1.29) & 2.84(1.60) & 2.23(1.59) & \textbf{0.47(0.65)} & 2.00(1.64) & 0.98(0.92) & 1.08(1.10) & 1.52(1.72) \\
CPOSS209 absolute & 209 & \parbox[t]{1.35cm}{\raggedright \cite{cposs209,batatia2026macepolar1polarisableelectrostaticfoundation}} & 2.70(1.46) & 1.73(1.42) & \underline{1.62(1.41)} & 2.94(1.55) & 4.74(1.64) & 5.26(1.70) & \textbf{1.06(1.41)} & 4.48(2.18) & 2.90(1.64) & 1.85(1.44) & 4.14(2.30) \\
CPOSS209 relative & 209 & \parbox[t]{1.35cm}{\raggedright \cite{cposs209,batatia2026macepolar1polarisableelectrostaticfoundation}} & \underline{0.45(1.02)} & 0.46(1.04) & 0.47(1.03) & 0.47(1.05) & 0.52(1.06) & 0.51(1.06) & 0.46(1.01) & 0.48(1.04) & 0.59(1.02) & \textbf{0.42(1.03)} & 0.71(1.22) \\
QUID & 96 & \parbox[t]{1.35cm}{\raggedright \cite{puleva2025quid}} & 0.62(0.41) & 0.63(0.42) & 0.61(0.44) & 0.59(0.45) & 0.66(0.47) & 0.69(0.46) & \textbf{0.26(0.33)} & 0.61(0.43) & 0.67(0.48) & 0.61(0.41) & \underline{0.58(0.77)} \\
PLF547 & 547 & \parbox[t]{1.35cm}{\raggedright \cite{kriz2020benchmarking}} & \textbf{0.35(0.67)} & \underline{0.40(0.76)} & 0.49(0.88) & 0.56(0.93) & 0.45(0.87) & 0.82(1.84) & 0.47(0.76) & 0.91(1.91) & 0.60(1.03) & 0.61(1.10) & 0.93(1.72) \\
NCIA-IHB100x10 & 1000 & \parbox[t]{1.35cm}{\raggedright \cite{ez2020-1}} & \underline{0.30(0.39)} & \textbf{0.30(0.39)} & 0.41(1.02) & 0.46(0.92) & 0.37(0.59) & 3.14(5.93) & 0.38(0.49) & 2.03(3.54) & 0.90(1.38) & 0.37(0.48) & 2.86(4.20) \\
PLA15 & 15 & \parbox[t]{1.35cm}{\raggedright \cite{kriz2020benchmarking}} & 10.3(3.50) & 10.2(3.24) & 9.36(4.55) & 9.08(6.93) & 14.4(4.28) & 13.7(6.45) & \textbf{3.68(3.49)} & 13.7(13.3) & 10.3(7.73) & 11.2(7.72) & \underline{6.60(4.32)} \\
S30L & 30 & \parbox[t]{1.35cm}{\raggedright \cite{Sure2015}} & 6.55(8.37) & 6.70(6.95) & \underline{5.78(5.39)} & 6.39(9.71) & 10.2(15.6) & 7.66(8.27) & \textbf{3.52(3.69)} & 18.8(51.9) & 6.85(5.46) & 6.61(8.43) & 6.90(8.66) \\
IONPI19 & 19 & \parbox[t]{1.35cm}{\raggedright \cite{Spicher2021_ionpi19}} & 0.99(1.45) & 0.93(1.31) & 1.11(1.55) & 1.26(1.58) & 1.12(1.63) & \underline{0.92(1.31)} & \textbf{0.82(1.23)} & 0.94(1.42) & 1.33(1.58) & 2.29(1.93) & 7.31(12.9) \\
LNCI16 & 16 & \parbox[t]{1.35cm}{\raggedright \cite{Gorges2022_LNCI16}} & 21.7(24.6) & 19.8(22.6) & 21.9(24.2) & 24.6(26.9) & 22.8(26.7) & 24.9(29.5) & \underline{17.2(26.5)} & 20.3(28.9) & 20.2(21.8) & \textbf{17.0(22.1)} & 27.0(33.5) \\
Alkali halides r $>$ 8 \AA{} & 52 & \parbox[t]{1.35cm}{\raggedright \cite{batatia2026macepolar1polarisableelectrostaticfoundation}} & \textbf{2.04(2.74)} & 5.55(7.95) & 4.34(5.13) & 7.93(9.14) & 23.9(8.45) & 21.9(10.7) & \underline{3.56(1.06)} & 24.0(8.52) & 4.71(3.50) & 6.77(6.82) & 5.17(2.35) \\
3dTMV & 28 & \parbox[t]{1.35cm}{\raggedright \cite{Liang2025,Neugebauer2023}} & \underline{10.0(12.0)} & 10.1(12.3) & 10.4(12.9) & \textbf{9.64(12.9)} & 10.4(14.6) & 10.2(12.3) & 10.9(14.8) & 10.3(11.8) & 10.3(12.3) & 10.2(12.2) & 27.8(42.4) \\
\end{xtabular}}
\end{widetext}

\end{document}